\pdfoutput=1

\documentclass{article}
\usepackage{iclr2027_conference,times}

\usepackage{amsmath,amsfonts,bm}

\def\eqref#1{equation~\ref{#1}}

\def\1{\bm{1}}

\DeclareMathAlphabet{\mathsfit}{\encodingdefault}{\sfdefault}{m}{sl}
\SetMathAlphabet{\mathsfit}{bold}{\encodingdefault}{\sfdefault}{bx}{n}

\usepackage{hyperref}
\usepackage{url}
\usepackage{graphicx}
\usepackage{wrapfig}
\usepackage{booktabs}
\usepackage[table]{xcolor}
\usepackage{caption}

\usepackage{tikz}
\usetikzlibrary{positioning,arrows.meta,fit,calc}
\usepackage{placeins}

\newcommand{\autocache}[1]{\textsc{AutoCache}}

\title{AutoCache: Agentic Search for LLM Prefix Cache Compression}

\author{Chi-Chih Chang$^{1,2\ast}$\quad  
Chien-Yu Lin$^{2}$  \quad 
Yahya Emara$^{1}$  \quad 
Ziang Song$^{2}$  \quad 
\textbf{Zihao Lin$^{2,3\ast}$} \quad \\ 
\textbf{Xilai Dai$^{1}$}\quad
\textbf{Xuan Kelvin Zou$^{2}$}\quad
\textbf{Kai-Chiang Wu$^{4}$}\quad 
\textbf{Carole-Jean Wu$^{2}$}\quad 
\textbf{Yang Song$^{2}$} \quad \\
\textbf{Qifan Wang$^{2}$}\quad 
\textbf{Ziheng Jiang$^{2}$}\quad
\textbf{Mohamed S. Abdelfattah$^{1}$}\quad 
\\$^1$Cornell University\quad
$^2$Meta \quad 
$^3$University of California, Davis \quad \\
$^4$National Yang Ming Chiao Tung University \\
}

\footnotetext{Work done at Meta}

\iclrfinalcopy
\begin{document}

\maketitle
\begin{abstract}
Storing and reusing computed states allows LLM serving systems to avoid redundant prefill computation for shared prefixes, reducing time to first token. As context lengths and the number of reusable prefixes grow, however, limited cache capacity forces evictions and expensive recomputation, making storage efficiency critical. This challenge is further complicated by modern hybrid architectures that maintain recurrent and sliding-window states in addition to KV caches, requiring compression strategies that account for model architecture, workload characteristics, and reconstruction cost.
We present \textsc{AutoCache}, an agent-driven framework that automatically discovers compression and reconstruction programs for prefix caches. Given a model, dataset, and accuracy target, \autocache{} explores a large combinatorial space of compression techniques to compose effective cache-compression recipes, refine existing methods, and discover data- and model-architecture-specific compression opportunities. On the RULER benchmark with 32K context, \autocache{} achieves $291.1\times$ KV-cache compression on Qwen3.5-9B, compared with $16.0\times$ for the strongest evaluated baseline. It does so by composing factorization, quantization, entropy coding, and protection of high-saliency cache entries in ways that would be difficult to design manually. More importantly, \autocache{} can seamlessly extend compression beyond KV caches to recurrent states in hybrid models. By discovering and exploiting a previously unexploited low-rank structure in these recurrent states, \autocache{} achieves $222.6\times$ compression of the total cache memory footprint. These results demonstrate the potential of automatically discovering compression algorithms that are tailored to the model architecture and workload, therefore enabling substantially more storage-efficient prefix caching for LLM serving.
\end{abstract}

\section{Introduction}
LLM-powered chatbots, coding assistants, and agents increasingly depend on reusing long contexts across requests.
Prefix caching makes this reuse efficient by retaining the model state computed for a shared prefix, allowing subsequent requests to skip repeated computation~\citep{zheng2024sglang,PageAttention}.
Its effectiveness, however, depends on how much reusable state the server can retain: as contexts and workloads grow, the limited cache storage triggers cache evictions, forcing the server to recompute the states that were previously cached~\citep{xie2025hicache}.
Compression can expand effective cache capacity, provided that the retained representation preserves model quality and can be restored efficiently.

\begin{figure}[h]
    \centering
    \includegraphics[width=1.0\linewidth]{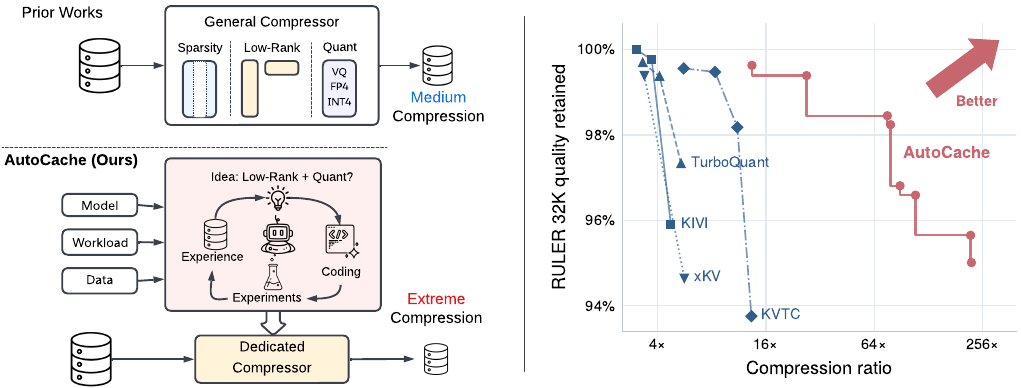}
    \vspace{2mm}
    \caption{Left: comparison of general compression plugins (top) and agentic search (bottom).
        Given a model, workload, and objective, the agent iteratively proposes, implements, and evaluates compression programs to produce a dedicated compressor.
        Right: whole-cache compression versus retained RULER quality for Qwen3.5-9B at 32K context; the \textsc{AutoCache} curve traces compressors found during search, and baselines compress only attention KV.
}
    \label{fig:teaser}
    \vspace{-3mm}
\end{figure}

Designing such a representation requires decisions that depend on both the model and its workload. A compressor must determine which redundancies to exploit, how to combine compression mechanisms, and where approximation can be tolerated. These decisions become more complex in hybrid architectures, whose \emph{cached state} may combine full-attention KV, sliding-window KV, and recurrent state with different structures and sensitivities~\citep{pan2025marconi,mistral}. Existing compression methods leverage particular mechanisms such as quantization~\citep{kivi,zandieh2025turboquant}, low-rank approximation~\citep{chang2025palu,chang2025xkv}, and sparsity~\citep{h2o,SnapKV}, or combine multiple mechanisms through direct composition~\citep{staniszewski2026kvcachetransformcoding}.

Only the full-attention KV cache has been tackled thus far, while other prefix cache components such as the recurrent state of hybrid models have been largely untouched (Section~\ref{sec:background}). Additionally, across different workloads the different data characteristics in the cache itself can lead to different effectiveness of each mechanism. Finding the different traits and integrating a dedicated compressor for each model and data by hand does not scale. These challenges motivate a broader research question: can we automatically design a compression recipe that adapts to the complete cached state and is tailored to the requirements of the target workload?

We present \textsc{AutoCache}, a framework for automatically designing compression algorithms for reusable LLM state (Figure~\ref{fig:teaser}).
Given a model, a workload, and accuracy requirements, \textsc{AutoCache} searches for compression algorithms that determine how the prefix state is stored and reconstructed, building on agentic program search~\citep{romeraparedes2024funsearch,novikov2025alphaevolve,lee2026metaharness}.
The search can alter cache representations, compose compression mechanisms, and specialize strategies across layers and state components, allowing \autocache{} to explore a large combinatorial design space and discover new compression algorithms tailored to the model and data as illustrated in Figure~\ref{fig:teaser}.

\autocache{} enables this search through an abstraction that decouples compression design from the serving system.
Candidates implement only \texttt{compress()} and \texttt{decompress()}, while the framework handles architecture-specific state extraction, storage, and restoration within SGLang's prefix-cache path~\citep{zheng2024sglang}.
This abstraction allows the search to explore diverse cache representations and evaluate them directly in a high-performance inference setting, measuring both persisted-byte savings and accuracy.

Across four hybrid models and long-context benchmarks, \textsc{AutoCache} discovers compressors adapted to different architectures and workloads. In the controlled KV-only comparison, it outperforms the strongest evaluated baseline on every model--workload pair while retaining approximately 95\% of uncompressed accuracy, reaching $291.1\times$ compression on Qwen3.5-9B compared with $16.0\times$ for the strongest human-designed baseline, KVTC~\citep{staniszewski2026kvcachetransformcoding}, which combines a transform, adaptive quantization, and entropy coding. Extending the search to recurrent and sliding-window state raises whole-cache compression from $19.0\times$ to $222.6\times$ on Qwen3.5-9B, yielding an order of magnitude higher compression ratio than the hand-tuned baselines, which leave the recurrent state untouched.
These results demonstrate the value of searching over compression designs tailored to the complete cached state.

We find that \autocache{} achieves these high compression rates by discovering sophisticated compression recipes that go well beyond applying existing techniques independently. The discovered recipes compose multiple compression mechanisms in non-obvious ways, specialize compression across layers and state components, and even introduce new algorithms that selectively preserve salient cache entries while aggressively compressing the remainder. On RULER, \autocache{} also discovers a data-dependent signal for identifying salient entries, despite searching with only a handful of examples. These results suggest that agentic search can uncover compression strategies that would be difficult to design manually, opening a new approach to prefix-cache optimization in modern LLM serving systems.

\section{Background and Motivation}
\label{sec:background}

\begin{figure}[htp]
    \centering
    \includegraphics[width=\textwidth]{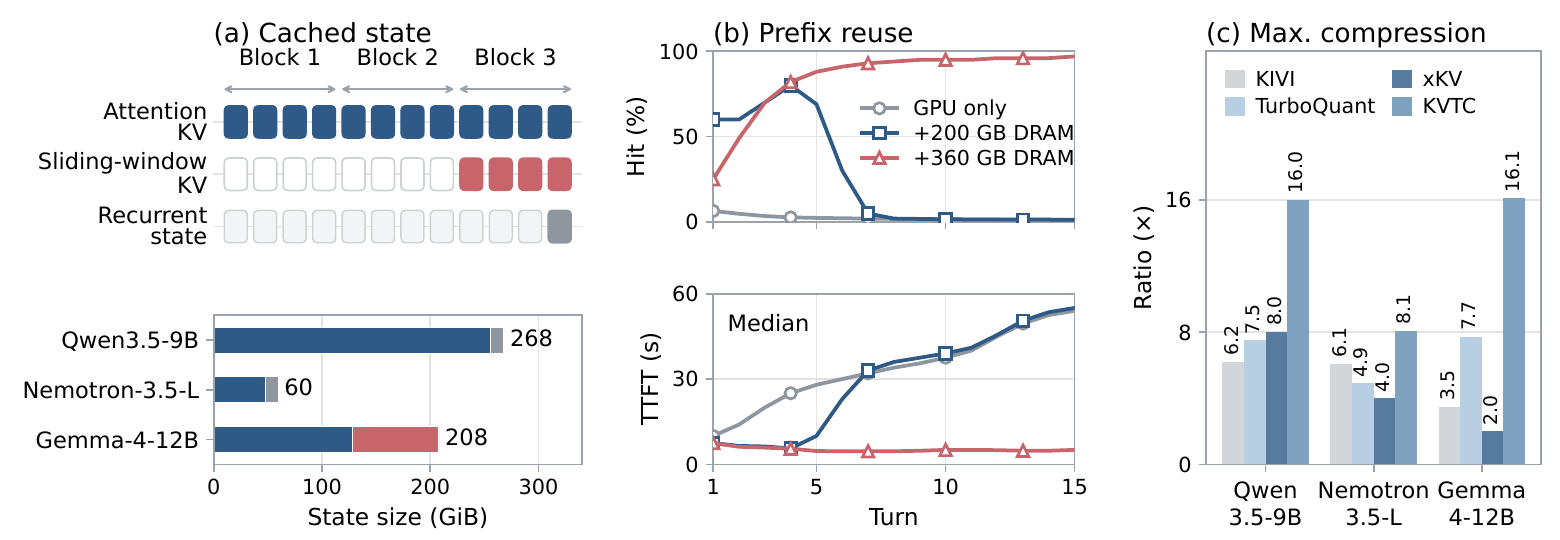}
    \caption{Cached-state composition, prefix reuse, and compressibility.
    (a) Tokens whose state each component retains (top), and total cached
    state for 256 prefixes of 32K tokens (bottom).
    (b) Prefix-cache hit rate and median time to first token (TTFT) per turn
    for Qwen3.5-9B served with SGLang HiCache~\citep{xie2025hicache} on
    TraceLab traces~\citep{zhu2026tracelab}.
    (c) Highest tested compression ratio of full-attention KV that retains
    approximately 95\% of each model's uncompressed RULER-32K
    accuracy~\citep{hsieh2024ruler}.}
    \label{fig:cache-motivation}
\end{figure}

\subsection{Cached State in Modern LLMs}
Prefix caching lets a server reuse computation for a shared prefix,
skipping its prefill~\citep{zheng2024sglang,pan2025marconi}. We call all
information needed to resume from a prefix its \emph{cached state}.
In a standard Transformer, this is the KV cache, which grows with
prefix length.

Hybrid models combine full attention with sliding-window
attention~\citep{mistral} or recurrent layers such as
Mamba~\citep{gu2023mamba}, Gated
DeltaNet~\citep{yang2025gateddeltanet,kimiteam2025kimilinearexpressiveefficient} and Kimi Delta Attention~\citep{kimiteam2025kimilinearexpressiveefficient, ling30tiny}. Sliding-window layers retain KV only for recent tokens, while recurrent
layers maintain a fixed-size state. Hybrid cached state thus combines
tensors with different shapes and statistics, with the mix varying
across architectures (Table~\ref{tab:models}).

\begin{wraptable}[10]{r}{0.6\textwidth}
    \vspace{-16pt}
    \caption{Hybrid model architectures. GDN: Gated DeltaNet; KDA: Kimi Delta Attention; GQA, MQA, MLA: grouped-query, multi-query, and multi-head latent attention; SWA: sliding-window attention.}
    \label{tab:models}
    \centering
    \small
    \resizebox{\linewidth}{!}{%
        \begin{tabular}{ll}
            \toprule
            \textbf{Model} & \textbf{Architecture} \\
            \midrule
            Qwen3.5-9B~\citep{qwen35}
                & GDN + GQA \\
            Nemotron-3.5-L-30B~\citep{nemotron35}
                & Mamba2 + GQA \\
            Ling-3.0-tiny~\citep{ling30tiny}
                & KDA + MLA \\
            Gemma-4-12B~\citep{gemma4}
                & SWA (GQA) + global MQA \\
            \bottomrule
        \end{tabular}%
    }
\end{wraptable}

At 32K tokens, state outside full-attention KV accounts for 4.5\% of
the cache in Qwen3.5-9B and 38\% in Gemma-4-12B
(Figure~\ref{fig:cache-motivation}(a)). If left uncompressed, even a small
share can dominate the remaining cache after aggressive compression of
full-attention KV. Compression must therefore cover the entire cached state.

\subsection{Cache Capacity and Time to First Token}
Prefix caching trades memory for computation. Every hit saves a prefill, and
every miss pays for one. How often the cache hits, in turn, depends largely on
how much state it can hold. Hierarchical caches such as SGLang
HiCache~\citep{xie2025hicache} expand this capacity by spilling cached state
from GPU memory to host memory and storage.

To see how much capacity matters in practice, we served Qwen3.5-9B with
HiCache on multi-turn coding-agent traces from
TraceLab~\citep{zhu2026tracelab} (Figure~\ref{fig:cache-motivation}(b)). With
GPU memory alone, the cache almost never hits, and median TTFT keeps rising as
conversations grow. Adding 200\,GB of host memory helps for the first few
turns, but around turn~5 the conversation histories no longer fit: the hit
rate drops to nearly zero, and TTFT climbs back to the GPU-only level. With
360\,GB, the histories keep fitting. The hit rate rises above 90\%, and median
TTFT stays around 5\,s, about ten times lower than in the other two settings
by turn~15. On this workload, reuse falls off a cliff once the working set
outgrows the cache capacity.

The sharp capacity threshold in Figure~\ref{fig:cache-motivation}(b) shows
that more storage translates directly into more reuse and lower TTFT.
Compression offers this extra capacity without adding memory: by shrinking
each cached prefix, it lets a fixed memory budget hold more reusable state and
sustain prefix reuse for longer. The more compactly a compressor can store the
cached state, the more of this TTFT gain it can recover.

\subsection{One Compressor, Different Behaviors Across Models}
Many KV-cache compressors have been proposed, each built around a particular
kind of redundancy. Quantization assumes that keys and values tolerate low
precision~\citep{kivi,zandieh2025turboquant}, low-rank projection assumes that
they lie close to a small subspace~\citep{chang2025palu}, and cross-layer
methods assume that neighboring layers store similar
information~\citep{chang2025xkv}. Composite methods such as GEAR~\citep{gear}
and KVTC~\citep{staniszewski2026kvcachetransformcoding} go a step further,
combining several of these ideas and adding transforms, residual correction,
or entropy coding on top.

In practice, we observe that how far a compressor can go depends strongly on
the model it is applied to. Figure~\ref{fig:cache-motivation}(c) reports the
highest compression ratio each method reaches while keeping approximately 95\% of
the model's RULER accuracy. The same method can land in very different places
across models: xKV ranks second on Qwen3.5-9B at $8.0\times$ but last on
Gemma-4-12B at only $2.0\times$, likely because Gemma already shares KV across
layers, leaving little cross-layer redundancy for xKV to remove. The ranking
among methods shifts as well: KIVI trails TurboQuant on Qwen3.5-9B and
Gemma-4-12B but outperforms it on Nemotron-3.5-L-30B. Combining techniques does
not make this go away. KVTC, which chains a transform, adaptive quantization,
and entropy coding, is the strongest method on all three models, yet its ratio
still drops from $16.0\times$ on Qwen3.5-9B and $16.1\times$ on Gemma-4-12B to
$8.1\times$ on Nemotron-3.5-L-30B. Compressibility thus depends on the model as
much as on the compressor, and a pipeline fixed in advance suits some models
better than others.
\section{\textsc{AutoCache}}
\label{sec:method}

\begin{figure}[htp]
    \centering
    \includegraphics[width=0.9\linewidth]{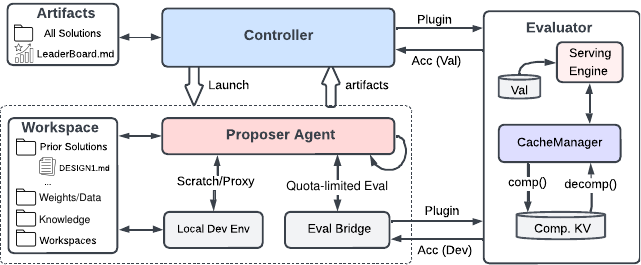}
    \caption{Overview of \textsc{AutoCache}. The proposer develops a
    compressor in a harness, runs local experiments, and can
    request a limited number of development evaluations. Candidates implement
    \texttt{compress()} and \texttt{decompress()} within the serving engine's
    cache manager. After each session, the controller evaluates the finalized
    candidate and records its implementation and measurements for subsequent
    sessions.}
    \label{fig:architecture}
\end{figure}

\textsc{AutoCache} searches for compression designs tailored to a model and
workload. It combines a compression design harness, which gives a proposer
agent the interface and resources to implement and test candidates, with a
controller that allocates the search budget and evaluates finalized designs.
Figure~\ref{fig:architecture} summarizes the system.

\subsection{Search Objective}
\label{sec:objective}

Section~\ref{sec:background} motivates compressing the complete cached state
while preserving task accuracy and fast prefix reuse. For a given model and
workload, let $\phi$ denote a compression design that maps a prefix's cached
state to a stored representation and reconstructs it when the prefix is
reused. Depending on the architecture, this state includes full-attention KV,
sliding-window KV, and recurrent state.

We measure compression ratio $R(\phi)$ and effective decompression bandwidth
$B(\phi)$, and maximize compression subject to accuracy and bandwidth floors:
\begin{equation}
\begin{gathered}
R(\phi)
=
\frac{\text{original bytes}}
     {\text{stored bytes}},
\qquad
B(\phi)
=
\frac{\text{original bytes}}
     {\text{decompression time}},
\\[3pt]
\phi^\star
=
\arg\max_{\phi} R(\phi)
\quad\text{s.t.}\quad
\mathrm{Acc}(\phi) \ge A_{\min},
\qquad
B(\phi) \ge B_{\min}.
\end{gathered}
\end{equation}
Stored bytes include all metadata required for reconstruction.
$\mathrm{Acc}(\phi)$ is the task accuracy when inference resumes from the
reconstructed state. The accuracy floor limits quality degradation, while
the bandwidth floor constrains the cost of restoring a cached prefix.

\subsection{Compression Design Harness}
\label{sec:abstraction}

\paragraph{Compression Interface.}
The harness isolates compression design from serving-system integration.
Each candidate implements two operations: \texttt{compress()}, which maps
the cached state to a stored representation, and \texttt{decompress()},
which reconstructs the state needed to resume inference. The representation
may contain tensors of arbitrary shapes and data types, together with
reconstruction metadata. Candidates can therefore combine compression
mechanisms and specialize them across layers and state components.

We implement this interface in SGLang's cache manager~\citep{zheng2024sglang}.
On cache insertion, the manager passes the complete cached state to
\texttt{compress()} and persists the returned representation. On reuse, it
invokes \texttt{decompress()} and restores the reconstructed state before
inference resumes. The framework handles architecture-specific cache layouts,
storage, and interaction with the inference engine.

\paragraph{Workspace Design.}
Each proposer works in an isolated workspace containing the target model's
weights, captured cached states, a small set of development inputs with
reference answers removed, and artifacts from previous sessions. Access to
the model and these examples allows the proposer to investigate compression
opportunities specific to the model and workload, including outliers,
low-rank structure, and cross-layer redundancy
(Section~\ref{sec:background}). The proposer can freely write and run GPU
programs to inspect these properties, prototype compression mechanisms,
measure reconstruction error, and benchmark decompression bandwidth against
$B_{\min}$. The harness provides these resources without prescribing a fixed
experimental sequence. The proposer chooses which analyses to run and when
to request development evaluation based on its current design hypothesis
and observed results. Proposers also build their own proxies; one, for
example, used the weights to recompute attention queries and weight key
error by them.

\paragraph{Quota-Limited Development Evaluation.}
Each proposer receives a limited number of development evaluations to refine
its candidate before final submission. The proposer may submit intermediate
candidates through the \emph{Eval Bridge} in Figure~\ref{fig:architecture}.
The evaluator runs them through the same serving path and returns aggregate
task accuracy and compression ratio on the development examples. Reference
answers and per-example evaluation outputs are withheld from the proposer.

This feedback allows the proposer to compare reconstruction proxies against task accuracy and revise misleading proxies. It also enables adjustment of the compression recipe, including ranks, bit widths, and other design settings. A promising mechanism may appear ineffective under an overly aggressive configuration; development evaluations allow the proposer to calibrate its operating point before assessing the mechanism itself. This reduces the risk of prematurely discarding useful mechanisms due to poorly chosen hyperparameters and provides the controller with a more informative basis for selecting promising designs.

\subsection{Search Controller}
\label{sec:loop}

\paragraph{Session Lifecycle.}
The controller repeatedly launches proposer sessions, each of which produces
one finalized compression candidate. After a session finishes, the controller
freezes the implementation, independently measures its decompression
bandwidth, and evaluates its task accuracy on validation examples disjoint
from the development examples. It records the implementation and measurements in the
search history, which subsequent proposers can inspect. The validation
examples and per-example outputs remain accessible only to the controller;
the recorded aggregate scores guide later search. Final selection chooses
the evaluated candidate with the highest compression ratio that satisfies
both the accuracy and bandwidth floors.

\paragraph{Search Policy.}
The controller assigns sessions to exploration or refinement using an
annealed $\epsilon$-greedy policy. With probability $\epsilon$, a session is
an \emph{exploration} session: it receives no designated parent and is asked
to develop a new compression design, with access to the complete search
history. Otherwise, it is a \emph{refinement} session: it starts from a
candidate on the current Pareto frontier of accuracy and compression ratio
and is asked to improve it.
When several refinement sessions run in parallel, the controller distributes
them across frontier candidates. As the search progresses, $\epsilon$
decreases, shifting the budget toward refining existing designs.
The search budget and development-evaluation quota are specified in
Section~\ref{sec:exp-setup}.

\section{Experiments}

\subsection{Experimental Setup}
\label{sec:exp-setup}

\paragraph{Models and Datasets.}
We evaluate \textsc{AutoCache} on four hybrid models that combine full attention with recurrent or sliding-window layers, as summarized in Table~\ref{tab:models}. This diversity yields substantially different forms of persistent inference state, allowing us to test whether a single search framework can discover effective compression designs across heterogeneous state representations rather than specializing to conventional KV caches only. We evaluate compression at a context length of 32K tokens using RULER~\citep{hsieh2024ruler} and MRCR~\citep{vodrahalli2024michelangelo}. RULER is a synthetic long-context benchmark that stresses retrieval and reasoning over information distributed throughout the context.
MRCR evaluates multi-round co-reference resolution and provides a complementary
workload in which the model must repeatedly distinguish and recover relevant
information from a long conversational context.

\paragraph{Search Configuration.} 
Each proposer session has a development-evaluation quota of three submissions, and each campaign places development samples with their labels stripped in the proposer workspace. The validation and test examples and their per-example outputs are never exposed to the proposer. We use Claude Code with Claude Opus 5 as the backend. We set the decompression-bandwidth floor $B_{\min}$ to 10\,GB/s in all campaigns, run three proposer sessions in parallel in each iteration, and use four H100 GPUs for the accuracy evaluations within the loop. For each campaign we search for 20 iterations. Appendix~\ref{app:compression} details the evaluation protocol.

\paragraph{Baselines.}
We compare against four representative KV-cache compression methods:
KIVI~\citep{kivi}, TurboQuant~\citep{zandieh2025turboquant}, KVTC~\citep{staniszewski2026kvcachetransformcoding}, and xKV~\citep{chang2025xkv}. These baselines operate on attention
key--value caches and do not compress other forms of persistent inference
state, such as Mamba state or sliding-window-attention state. Therefore, for
a controlled comparison, we report each discovered compressor's
full-attention KV ratio, with all shared metadata and overhead charged to the
KV cache (Appendix~\ref{app:ratio}). These compressors also compress the
recurrent or sliding-window state, which can only lower the accuracy we
report.
KIVI applies low-bit quantization to cached keys and values; TurboQuant uses
rotation-based low-bit quantization; KVTC combines a transform, adaptive quantization, and entropy coding; and xKV exploits redundancy across layers through low-rank
representations.

\subsection{Main Evaluation Results}
\begin{figure}[htp]
    \centering
    \includegraphics[width=1.0\linewidth]{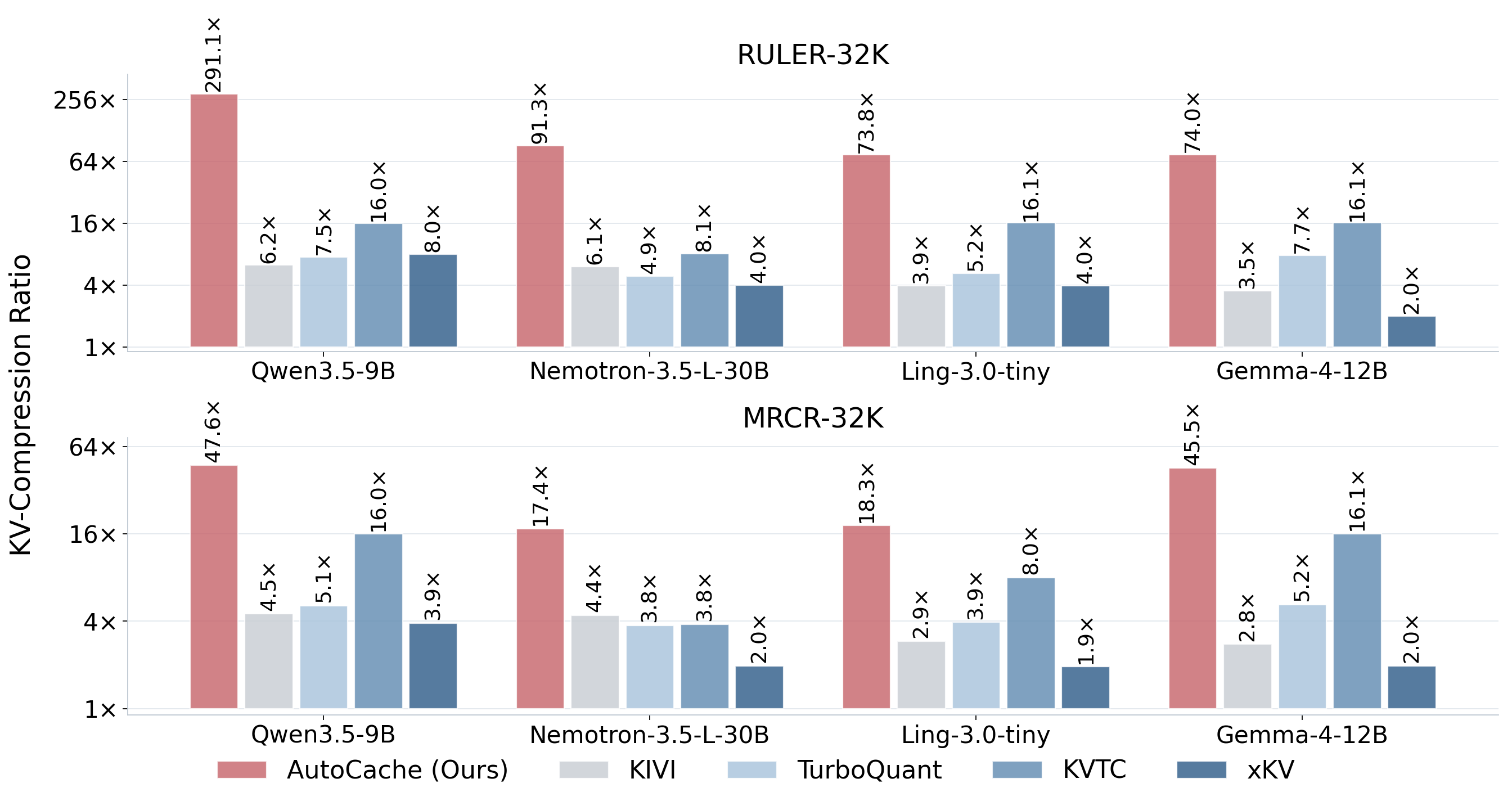}
    \caption{Main KV-Cache Results. Maximum achievable KV-cache compression ratios subject to retaining approximately 95\% of each model and task's uncompressed accuracy.}
    \label{fig:kv-main}
\end{figure}
Figure~\ref{fig:kv-main} reports KV compression ratios at 32K context. We
count only the attention KV cache of each \textsc{AutoCache} compressor so that it is
directly comparable with existing KV-only baselines. Across both workloads,
\textsc{AutoCache} consistently finds more aggressive compression schemes, while the
achievable compression varies substantially across architectures.

\paragraph{KV-Cache Compression Results.}
\begin{wrapfigure}[16]{r}{0.45\textwidth}
    \vspace{-20pt}
    \centering
    \includegraphics[width=0.42\textwidth]{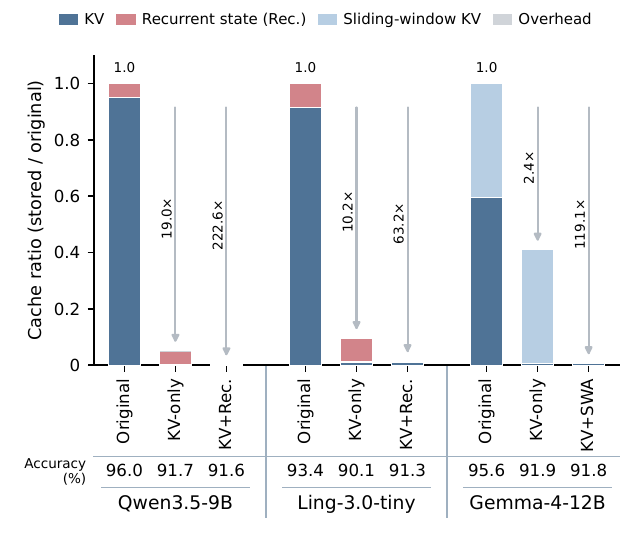}
    \caption{Whole-cache compression ratios, with accuracy (\%) under each configuration.}
    \label{fig:whole-cache}
    \vspace{-10pt} %
\end{wrapfigure}
On RULER, the largest gains are observed on Qwen3.5-9B and Nemotron-3.5-L-30B:
$291.1\times$ and $91.3\times$ are reached by \textsc{AutoCache}, compared with
$16.0\times$ and $8.1\times$ for KVTC, the strongest baseline. Lower compression is achieved on
Ling-3.0-tiny and Gemma-4-12B, since their KV representations are already
compact: MLA is used in Ling and KV sharing in Gemma, so less redundancy is left
in the KV cache. Even so, \textsc{AutoCache} still improves over the
strongest baseline on both models. MRCR is harder to compress than RULER for every method. We attribute this to a difference in dataset characteristics. On RULER, the agents exploit the repetitive haystack, which compresses well, and the needle, which stands out from the haystack as an outlier and is kept at higher precision (Section~\ref{sec:discovered}). Even on MRCR, which lacks this structure,
\textsc{AutoCache} still outperforms the strongest baseline on every model.

\paragraph{Whole-Cache Joint Compression Results.}
Figure~\ref{fig:whole-cache} demonstrates the importance of co-designing
compression across heterogeneous cache states rather than optimizing the KV
cache in isolation. As KV compression becomes more aggressive, previously secondary
states can become the new memory bottleneck. On Qwen3.5-9B and Ling-3.0-tiny,
leaving the recurrent state uncompressed limits whole-cache compression to
$19.0\times$ and $10.2\times$ respectively, despite it occupying only a small fraction of
the original cache. Jointly compressing KV and recurrent state raises these ratios to
$222.6\times$ and $63.2\times$ at comparable accuracy. On Gemma-4-12B, also compressing the sliding-window KV reaches $119.1\times$, again at comparable accuracy.

\subsection{What Does the Agent Discover and Exploit?}
\label{sec:discovered}

\paragraph{Novel Combinations Over a Wide Range of Methods.}
\textsc{AutoCache} discovers compression algorithms that coordinate multiple mechanisms and adapt their settings across components. For Qwen3.5-9B on RULER, a joint low-rank projection across all layers' keys and values reduces KV dimensionality, prediction exploits redundancy across tokens in the projected representation, and entropy coding further compresses the quantized prediction residuals. The compressor selectively allocates extra bits to correct tokens poorly captured by the low-rank representation, while encoding recurrent state through separate low-rank factors. It also selects ranks and precision at a fine granularity, combining aggressive compression with targeted error correction. This example illustrates the sophistication of the discovered design: the agent determines how compression stages fit together and how precision is allocated within the resulting pipeline. Appendix~\ref{app:findings} examines this compressor in detail.

\paragraph{Token Protection (RULER-Specific).}
On RULER, the search discovers a \emph{token-protection} policy: it keeps a few token entries at higher precision while compressing the rest more aggressively. The Qwen3.5-9B compressor projects the keys and values onto a low-rank basis, and
the tokens with the largest projection error receive an extra correction,
selected without reading the query. Our analysis shows
that on RULER's repetitive haystacks these tokens include the needle
(Appendix~\ref{app:task-specific}). We read this discovery in two ways. First,
\autocache{} can identify a trait of the dataset and exploit it automatically.
Second, it exposes a limitation of synthetic benchmarks for long-context
capability: the needle can often be located from statistics of the cache
alone.

\paragraph{Low-Rank Recurrent State (Architecture Trait).}
Figure~\ref{fig:whole-cache} shows that \autocache{} also compresses the
recurrent state. The proposers found that each head's recurrent state is low-rank and can be reconstructed with a few singular vectors
(Appendix~\ref{app:state-rank}). This property holds across Qwen3.5-9B,
Ling-3.0-tiny, and Nemotron-3.5-L-30B, but their number is
model-specific: the median head holds 90\% of its energy in one direction on
Nemotron-3.5-L-30B and in two to three on the other two models. On Qwen3.5-9B,
two RULER compressors keep rank one in all or most heads, because RULER accuracy barely depends on the state. To the best of our knowledge, this is the first work that discovers and exploits the low-rank property of the recurrent state.

\subsection{Ablation Studies}
\label{sec:ablation}

\begin{figure}[ht]
    \centering
    \includegraphics[width=\linewidth]{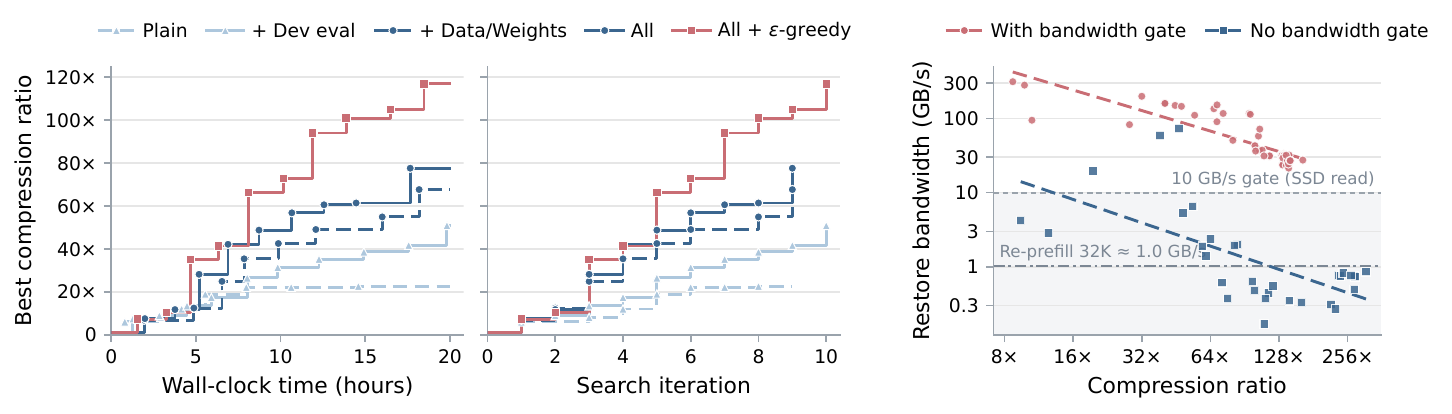}
    \caption{
        Ablations on Qwen3.5-9B with RULER-32K. Left and middle: best compression ratio
        over wall-clock time and search iteration as search components are added.
        Right: restore bandwidth with and without the 10\,GB/s bandwidth gate; without
        the gate, search favors more compact but slower-to-restore designs.
    }
    \label{fig:ablation}
\end{figure}

We ablate each search component on Qwen3.5-9B with RULER-32K, running each
ablation campaign for 10 iterations (about 20 hours).
\emph{Plain} has neither development evaluations nor model access;
\emph{+ Dev eval} and \emph{+ Data/Weights} add one each; and \emph{All} has both.
These four let proposers choose their own parents, while
\emph{All + $\epsilon$-greedy} has the controller assign them. 

\paragraph{Impact of Different Customized Components in the Agent Loops.}
Providing model access substantially improves search performance: at 20 hours,
the best compression ratio increases from $22.7\times$ to $67.6\times$
without development evaluations, and from $50.9\times$ to $77.6\times$ with
them. Development evaluation provides an additional improvement, raising the
best ratio from $22.7\times$ to $50.9\times$ without model access and from
$67.6\times$ to $77.6\times$ with it, although the wall-clock curves show the
additional evaluation cost. Finally, adding the controller's
$\epsilon$-greedy strategy further increases the best ratio to $116.8\times$,
compared with $77.6\times$ for \emph{All}. These trends suggest that compression design is strongly model-dependent and
that repeatedly refining the current best candidate may miss better design
directions. Grounding, development feedback, and explicit exploration therefore
play complementary roles in the search.

\paragraph{Decompression Bandwidth Gate.}
Figure~\ref{fig:ablation} (right) compares the gated
\emph{All + $\epsilon$-greedy} campaign with a separate ungated campaign timed
under the same protocol. Without an explicit bandwidth
constraint, proposers are biased toward designs that maximize memory savings, even when they require expensive reconstruction. Some candidates' decompression speeds even drop below that of re-prefill, losing the benefit of caching. With the gate, none of the candidates falls below 10\,GB/s, with a median of 95\,GB/s in the plotted range. The fitted trends differ by more than $10\times$ across the range. Thus, the bandwidth gate changes the search preference itself, steering proposers away from compact but computationally inefficient representations toward designs that are both memory-efficient and fast to restore.

\section{Related Work}

\paragraph{KV-Cache Compression.}
KV-cache compression has been explored along several dimensions. Token-eviction methods reduce the number of cached positions by retaining tokens estimated to be important, scored by attention~\citep{h2o}, by context reconstruction without access to the query~\citep{kim2025kvzip}, or by the distance of each key from the key centroid~\citep{datta2026manifoldkv}; quantization methods reduce the precision of retained keys and values~\citep{kivi,zandieh2025turboquant}; low-rank methods exploit structure within the hidden dimension~\citep{chang2025palu}; and cross-layer methods exploit redundancy between layers~\citep{liu2024minicache,chang2025xkv}. Recent work increasingly combines multiple mechanisms. GEAR~\citep{gear} augments quantization with low-rank and sparse error correction, while KVTC combines a transform, adaptive quantization, and entropy coding~\citep{staniszewski2026kvcachetransformcoding}. Recent work has begun to automate parts of KV-cache optimization. KVTuner searches
layer-wise precision assignments~\citep{li2025kvtuner}, while EvolKV searches layer-wise
cache budgets~\citep{yu2025evolkv}. Vortex searches programmable sparse-attention and
index-selection strategies~\citep{chen2026vortex}, and concurrent CacheCraft uses LLM-guided program evolution to discover executable token-eviction policies~\citep{poudel2026cachecraft}. \textsc{AutoCache} differs in the breadth of its design space: rather than fixing the
compression mechanism in advance, it searches over how KV tensors are represented
in compact form and how that representation is reconstructed for model execution.

\paragraph{Agentic Search.}
A growing body of work uses LLM-powered agents to propose executable programs and iteratively improve them using feedback from external evaluators~\citep{novikov2025alphaevolve,cheng2025adrs}. FunSearch~\citep{romeraparedes2024funsearch} combines program generation with evolutionary selection, while Meta-Harness~\citep{lee2026metaharness} enables proposers to inspect prior programs, scores, and execution traces. For LLM efficiency, CAKE~\citep{ye2026cake} applies agentic search to GPU kernels, while VibeServe~\citep{kamahori2026vibeserve} uses coding agents to generate complete serving-system implementations from scratch, assuming the underlying algorithms are fixed. \textsc{AutoCache} extends this paradigm to the cache-compression algorithms themselves.
\section{Conclusion}
We present \textsc{AutoCache}, a framework for automatically designing compression recipes tailored to the target architecture and data. Across four models and two long-context workloads, we find that \autocache{} discovers model-specific and data-specific compression recipes that incorporate combinations of existing and new compression methods. We believe that the discovered methods would be difficult to design manually, and we hope that the \autocache{} framework and our studies can bring forth a new paradigm of prefix cache compression in LLM serving systems. 

\section*{AI Use Statement}

Generative AI was used both as a component of the research methodology and
as an assistant during the development and preparation of this work.

As part of the methodology evaluated in this paper, \textsc{AutoCache} uses
coding agents based on Claude Opus 5 through Claude Code to propose, implement,
analyze, and iteratively refine cache-compression programs. The agents were
provided with controlled access to model artifacts, local analysis tools, and
a quota-limited development evaluator. Candidate compressors produced by the
agents were executed and evaluated by our external evaluation harness; reported
accuracy, compression ratio, and decompression performance were obtained from
these executions rather than from the agents' own assessments.

Generative AI tools, including ChatGPT and Claude, were also used by the
authors during research development for brainstorming and refining research
ideas, providing feedback on experimental methodology, assisting with software
development and debugging, analyzing and interpreting experimental results,
drafting and editing portions of the manuscript, improving presentation and
organization, and assisting with the creation and refinement of figures.

The authors reviewed and revised all AI-assisted research artifacts, code,
analyses, figures, and manuscript text used in the final submission. Experimental
claims and quantitative results were verified using the authors' evaluation
infrastructure. The authors take responsibility for the final content of the
paper and for all claims and artifacts produced with the assistance of
generative AI.

\bibliography{iclr2027_conference}
\bibliographystyle{iclr2027_conference}
\appendix
\clearpage
\section{Case Study: Agent-Discovered Findings from the Qwen3.5-9B Campaign}
\label{app:findings}

This section details the findings of Section~\ref{sec:discovered}.
Appendix~\ref{app:case-combine} describes how the Qwen3.5-9B RULER
compressor is composed. Appendix~\ref{app:lowrank} shows what it gains by
fitting one low-rank basis to all layers, keys and values, unlike xKV.
Appendix~\ref{app:token-pred} explains how it predicts tokens from earlier
tokens and entropy-codes the rest. Appendix~\ref{app:task-specific} covers the
few tokens that hold the answer, and Appendix~\ref{app:state-rank} the
recurrent state.

\subsection{Anatomy of the Qwen3.5-9B RULER Compressor}
\label{app:case-combine}

\begin{figure}[!htb]
\centering
\begin{tikzpicture}[x=1cm,y=1cm,font=\scriptsize,>=stealth]
\tikzset{
  pnl/.style={draw=black!45,rounded corners=2pt},
  ttl/.style={anchor=west,font=\scriptsize\bfseries},
  pcap/.style={anchor=south,align=center,text width=4.0cm,inner sep=1pt},
  kc/.style={draw=black!60,fill=blue!18,inner sep=0pt},
  vc/.style={draw=black!60,fill=orange!28,inner sep=0pt},
  gc/.style={draw=black!60,fill=black!12,inner sep=0pt},
  tk/.style={draw=black!60,fill=white,inner sep=0pt,minimum width=0.3cm,minimum height=0.3cm},
  lam/.style={draw=black!70,fill=white,circle,inner sep=0.6pt,font=\tiny},
  ar/.style={->,black!70}}
\def\PW{4.3}\def\PH{2.7}
\foreach \c/\r/\t/\l in {0/0/{(1) Standardize}/0, 1/0/{(2) Join and project}/1, 2/0/{(3) Choose rank and precision}/1,
                         0/1/{(4) Predict across tokens}/0, 1/1/{(5) Quantize and entropy-code}/0, 2/1/{(6) Patch outlier tokens}/0} {
  \begin{scope}[shift={(\c*4.55,-\r*2.95)}]
    \draw[pnl] (0,0) rectangle (\PW,\PH);
    \node[ttl] at (0.05,\PH-0.2) {\t};
    \ifnum\l=1 \node[lam] at (\PW-0.25,\PH-0.22) {$\lambda$}; \fi
  \end{scope}
}
\foreach \x in {4.3,8.85} { \draw[ar,thick] (\x,1.35) -- (\x+0.25,1.35); \draw[ar,thick] (\x,-1.6) -- (\x+0.25,-1.6); }
\begin{scope}[shift={(0,0)}]
  \draw[black!50] (0.25,1.0) -- (1.85,1.0);
  \node[kc,minimum width=0.28cm,minimum height=0.95cm,anchor=south] at (0.5,1.0) {};
  \node[kc,minimum width=0.28cm,minimum height=0.3cm,anchor=south] at (0.87,1.0) {};
  \node[vc,minimum width=0.28cm,minimum height=0.6cm,anchor=south] at (1.24,1.0) {};
  \node[vc,minimum width=0.28cm,minimum height=0.18cm,anchor=south] at (1.61,1.0) {};
  \node at (1.05,0.8) {keys, values $\mathbf{u}_{t,b}$};
  \draw[ar] (1.95,1.3) -- (2.4,1.3);
  \draw[black!50] (2.5,1.0) -- (4.1,1.0);
  \foreach \i/\s in {0/kc,1/kc,2/vc,3/vc}
    \node[\s,minimum width=0.28cm,minimum height=0.5cm,anchor=south] at (2.75+\i*0.37,1.0) {};
  \node at (3.3,0.8) {$\mathbf{x}_{t,b}$};
  \node[pcap] at (\PW/2,0.07) {zero mean, same scale; then weighted};
\end{scope}
\begin{scope}[shift={(4.55,0)}]
  \foreach \i in {0,...,7} {
    \node[kc,minimum width=0.2cm,minimum height=0.28cm] at (0.35+\i*0.2,2.0) {};
    \node[vc,minimum width=0.2cm,minimum height=0.28cm] at (1.95+\i*0.2,2.0) {};
  }
  \node[anchor=east] at (4.25,1.72) {joined row $\mathbf{x}_t$};
  \draw[ar] (1.85,1.82) -- (1.85,1.55);
  \node[draw=black!70,fill=black!5,rounded corners=1pt,inner sep=1.5pt] at (1.85,1.36) {basis $\hat{\boldsymbol{\Phi}}$};
  \node[anchor=west] at (2.6,1.36) {1 of 3 sources};
  \draw[ar] (1.85,1.17) -- (1.85,0.92);
  \foreach \i in {0,...,4} \node[gc,minimum width=0.2cm,minimum height=0.25cm] at (1.45+\i*0.2,0.77) {};
  \node[anchor=west] at (2.6,0.77) {coefficients $\mathbf{z}_t$};
  \node[pcap] at (\PW/2,0.07) {one long row $\rightarrow$ a few numbers};
\end{scope}
\begin{scope}[shift={(9.1,0)}]
  \draw[black!50] (0.35,0.8) -- (3.95,0.8);
  \foreach \i/\h in {0/1.15,1/0.9,2/0.68,3/0.5,4/0.36}
    \node[gc,minimum width=0.3cm,minimum height=\h cm,anchor=south] at (0.65+\i*0.42,0.8) {};
  \foreach \i/\h in {5/0.3,6/0.25,7/0.2}
    \node[draw=black!40,fill=white,inner sep=0pt,minimum width=0.3cm,minimum height=\h cm,anchor=south] at (0.65+\i*0.42,0.8) {};
  \draw[black!70,dashed] (2.54,0.7) -- (2.54,2.05);
  \node[anchor=west] at (2.62,1.85) {dropped};
  \node[anchor=east] at (2.5,1.85) {kept};
  \node[anchor=west] at (0.3,0.62) {directions $j$};
  \node[pcap] at (\PW/2,0.07) {stronger $\rightarrow$ relatively finer step};
\end{scope}
\begin{scope}[shift={(0,-2.95)}]
  \foreach \i in {0,...,10} \node[tk] (t\i) at (0.4+\i*0.33,1.4) {};
  \foreach \i in {2,5} \node[tk,fill=green!35] at (0.4+\i*0.33,1.4) {};
  \foreach \i in {8,9} \node[tk,fill=violet!30] at (0.4+\i*0.33,1.4) {};
  \node[tk,draw=black,very thick] at (0.4+10*0.33,1.4) {};
  \draw[ar] (t2.north) to[bend left=35] (t10.north);
  \draw[ar] (t5.north) to[bend left=35] (t10.north);
  \draw[ar] (t8.south) to[bend right=45] (t10.south);
  \draw[ar] (t9.south) to[bend right=60] (t10.south);
  \node[anchor=west] at (0.1,2.22) {matched $\hat{\mathbf{z}}_{m_t},\hat{\mathbf{z}}_{m'_t}$};
  \node at (2.95,0.8) {$\hat{\mathbf{z}}_{t-2},\hat{\mathbf{z}}_{t-1}$};
  \node at (3.95,0.8) {$\mathbf{z}_t$};
  \node[pcap] at (\PW/2,0.07) {predict $\mathbf{p}_t$; keep $\mathbf{d}_t=\mathbf{z}_t-\mathbf{p}_t$};
\end{scope}
\begin{scope}[shift={(4.55,-2.95)}]
  \node[anchor=west] at (0.1,1.95) {$d_{t,j}/\delta_j$};
  \node at (2.05,1.95) {\texttt{0.1}}; \node at (2.05,1.35) {\texttt{0}}; \node at (2.05,0.75) {\texttt{0}};
  \node at (2.65,1.95) {\texttt{-1.1}}; \node at (2.65,1.35) {\texttt{-1}}; \node at (2.65,0.75) {\texttt{110}};
  \node at (3.25,1.95) {\texttt{0.0}}; \node at (3.25,1.35) {\texttt{0}}; \node at (3.25,0.75) {\texttt{0}};
  \node at (3.85,1.95) {\texttt{2.2}}; \node at (3.85,1.35) {\texttt{2}}; \node at (3.85,0.75) {\texttt{1110}};
  \draw[ar] (0.5,1.78) -- (0.5,1.52);
  \node[anchor=west] at (0.1,1.35) {integers $k_{t,j}$};
  \draw[ar] (0.5,1.18) -- (0.5,0.92);
  \node[anchor=west] at (0.1,0.75) {bits};
  \node[pcap] at (\PW/2,0.07) {frequent values cost few bits};
\end{scope}
\begin{scope}[shift={(9.1,-2.95)}]
  \draw[black!50] (0.3,0.8) -- (4.0,0.8);
  \foreach \i/\h in {0/0.2,1/0.26,2/0.18,3/0.22,4/0.3,5/0.19,7/0.24,8/0.2,9/0.27,10/0.21}
    \node[draw=black!60,fill=white,inner sep=0pt,minimum width=0.22cm,minimum height=\h cm,anchor=south] at (0.5+\i*0.33,0.8) {};
  \node[draw=black!60,fill=red!45,inner sep=0pt,minimum width=0.22cm,minimum height=1.2cm,anchor=south] (bad) at (0.5+6*0.33,0.8) {};
  \node[anchor=west] at (2.85,1.85) {+ patch};
  \draw[ar] (2.87,1.85) -- (bad.east |- 0,1.85);
  \node[anchor=west] at (0.15,1.6) {error $e_t$ per token};
  \node[pcap] at (\PW/2,0.07) {only tokens far above the typical error};
\end{scope}
\begin{scope}[shift={(0,-4.55)}]
  \draw[pnl] (0,0) rectangle (6.55,1.35);
  \node[ttl] at (0.05,1.15) {Recurrent state (24 layers)};
  \node[lam] at (6.3,1.13) {$\lambda$};
  \node[draw=black!60,fill=cyan!18,inner sep=0pt,minimum width=0.62cm,minimum height=0.62cm] at (0.9,0.48) {};
  \node at (1.55,0.48) {$\approx$};
  \node[draw=black!60,fill=cyan!18,inner sep=0pt,minimum width=0.16cm,minimum height=0.62cm] at (1.95,0.48) {};
  \node at (2.25,0.48) {$\times$};
  \node[draw=black!60,fill=cyan!18,inner sep=0pt,minimum width=0.62cm,minimum height=0.16cm] at (2.8,0.48) {};
  \node[anchor=west,align=left] at (3.35,0.48) {each head's matrix as\\two thin matrices};
\end{scope}
\begin{scope}[shift={(6.85,-4.55)}]
  \draw[pnl] (0,0) rectangle (6.55,1.35);
  \node[ttl] at (0.05,1.15) {Restore};
  \node[align=center,text width=6.3cm] at (3.275,0.48) {unpack $\rightarrow$ undo prediction $\rightarrow$ joined rows $\rightarrow$ rescale\\$\rightarrow$ add patch $\rightarrow$ undo (1) $\rightarrow$ restore key norm};
\end{scope}
\end{tikzpicture}
\caption{The Qwen3.5-9B RULER compressor; symbols are defined in the paragraphs below.
Stages (1)--(6) turn the key and value vectors $\mathbf{u}_{t,b}$ of token $t$ into a
standardized and sensitivity-weighted joined row $\mathbf{x}_t$, its coefficients
$\mathbf{z}_t$, and the differences $\mathbf{d}_t$, stored as integers. Blue:
keys; orange: values. (1) Bar height is a vector's scale (four of
the 16 vectors shown). (2) Gray cells are
coefficients. (3) Bar height is how much of the cache a direction explains;
white bars are dropped. (4) Green: the two matched tokens; purple: the
previous two; outlined: the current token. (5) $\delta_j$ is the step of
direction $j$ and $k_{t,j}$ the stored integer; the bit strings are
illustrative (a real entropy coder spends less than one bit on a frequent 0).
(6) Bars are per-token errors $e_t$; red is a patched token. Bottom: the
recurrent state (cyan), and restoration, which undoes the stages. A
$\lambda$ mark: the choice minimizes $E+\lambda S$
(Equation~\ref{eq:qwen-rate-distortion}).}
\label{fig:qwen-pipeline}
\end{figure}
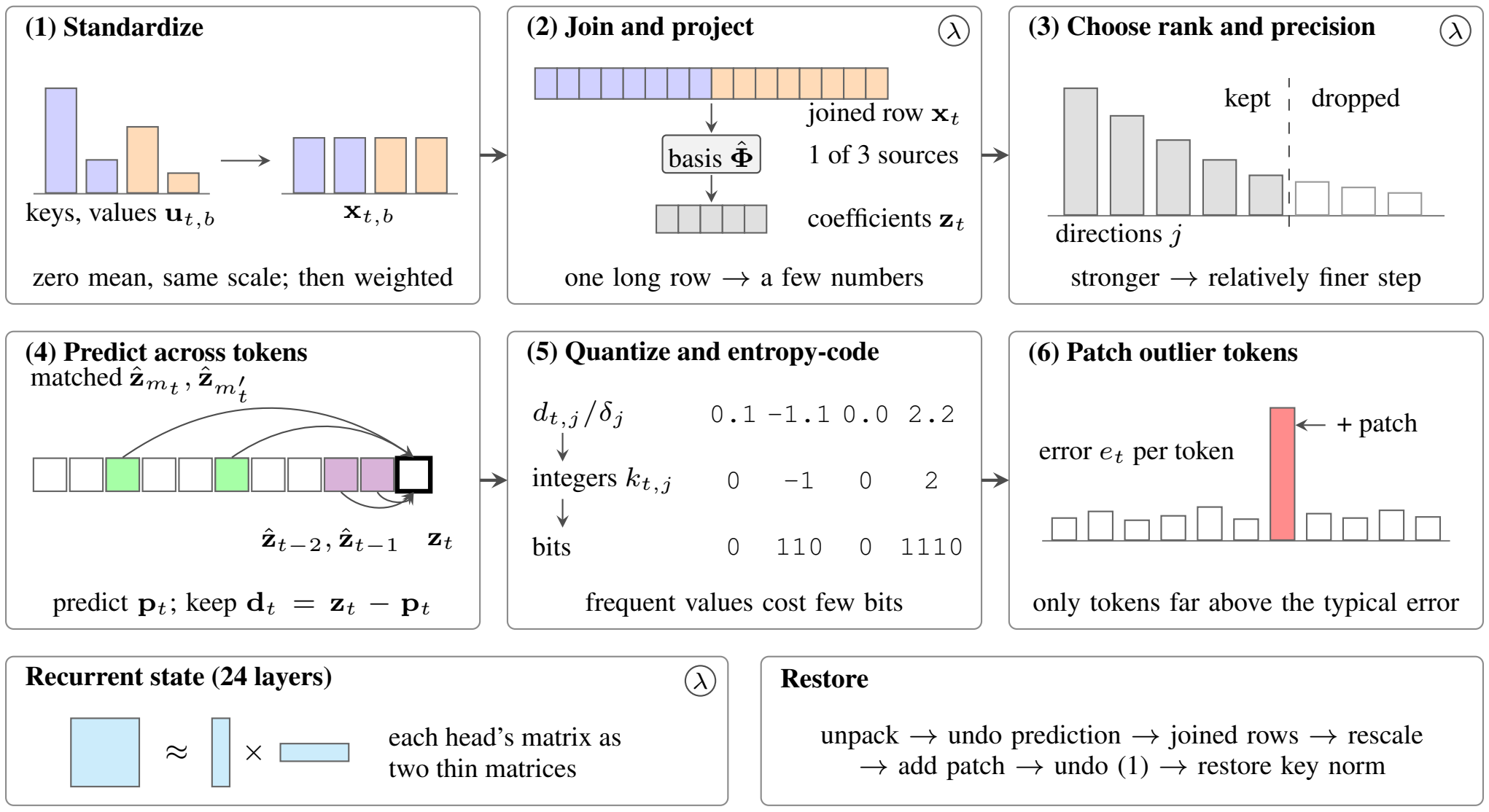

The reported Qwen3.5-9B RULER compressor (the shaded \textsc{AutoCache} row of
Table~\ref{tab:curve-kv-ruler-qwen}) compresses the cache of one prompt at a
time; we call this prompt and its cache a request. The compressor rests on
three observations about the cache. A token's keys and values in different layers are correlated, so a few
shared directions describe them. Tokens resemble earlier tokens, so most of a
token can be predicted. A few tokens fit neither pattern, so they need a
separate correction. Figure~\ref{fig:qwen-pipeline} shows the six stages built
on these observations. One rule, given before the stages, sets how much each
stage keeps.

\paragraph{What Is Compressed.}
Qwen3.5-9B has 32 layers. Eight are full-attention layers, which keep a
KV cache: for each token, a key and a value of 1,024 numbers each. A token
therefore has $8\times2=16$ such vectors. We number them
$b=1,\dots,16$: each $b$ is the key or the value of one layer, and
$\mathbf{u}_{t,b}$ is vector $b$ of token $t$. The other 24 are
linear-attention layers. They keep no entry per token; instead they summarize
all past tokens in a recurrent state, one matrix of fixed shape per attention
head.
The compressor receives the keys, the values and the recurrent state.

\paragraph{One Rule for Every Choice.}
Several stages below make a choice: which basis to use, how many
directions to keep, and how finely to round each. Every choice is made anew
for each request, by one rule that balances reconstruction error against
stored size. Among the candidates $c$ for a choice, the compressor picks the
one that minimizes
\begin{equation}
\mathcal{J}_{\lambda}(c) = E(c) + \lambda S(c),
\qquad \lambda \geq 0,
\label{eq:qwen-rate-distortion}
\end{equation}
where $E(c)$ is the reconstruction error, measured on the vectors as
stage (1) leaves them, and $S(c)$ is the number of stored bits. The trade-off
parameter $\lambda$ is the error reduction required per extra bit: a larger
$\lambda$ gives a smaller output, with fewer directions and coarser rounding.
$\lambda$ is a fixed setting of the compressor, the same for every request;
only the basis, the number of directions kept and the rounding it yields
differ. The rule uses
reconstruction error only; task accuracy is measured separately.

\paragraph{(1) Standardize.}
The 16 vectors differ in offset and scale: each layer's keys, and each
layer's values, have their own. The compressor removes both, one vector at a
time. For vector $b$, it first subtracts from each of the 1,024 entries that
entry's average over the request's tokens. It then divides the vector by its
root-mean-square over the request. All 16 vectors now have zero mean and the
same scale (Figure~\ref{fig:qwen-pipeline}, panel 1). The averages and one
scale per $b$ are stored, since restoration needs them. Last, the compressor
multiplies each vector by a fixed sensitivity weight, one per $b$. The
sensitivity weight reflects how strongly the model's output reacts to an
error in that layer's keys (or values), so that later stages spend more bits
where an error costs more. The sensitivity weights were measured once,
offline, by adding noise to the keys or the values of one layer at a time. We
write $\mathbf{x}_{t,b}$ for the standardized and sensitivity-weighted vector.

\paragraph{(2) Join and Project.}
The 16 vectors $\mathbf{x}_{t,b}$ of token $t$ are joined into one row
$\mathbf{x}_t$ of $16\times1{,}024=16{,}384$ numbers, the joined row. Each
joined row is described by its coordinates along a small set of directions
shared by all tokens of the request, the basis $\hat{\boldsymbol{\Phi}}$. We
call these coordinates the coefficients
$\mathbf{z}_t=\mathbf{x}_t\hat{\boldsymbol{\Phi}}^{\top}$ of the token; its
entry $z_{t,j}$ belongs to direction $j$ (panel 2). Throughout, a hat marks a
quantity as the decompressor will have it: the basis is itself rounded before
it is stored, and the joined rows are projected onto the rounded basis.

The basis must be stored too. It can come from three sources, which
trade accuracy for size. The request's \emph{own basis}, its principal
directions stored in full, fits best and costs the most bits. A
\emph{dictionary subset} costs the least: the dictionary is a fixed set of
directions, computed once from the caches of other prompts and shipped with
the compressor, so only the positions of the chosen directions are stored.
\emph{Dictionary combinations} lie in between: for each combination, the
compressor stores how much of each dictionary direction it contains. The
compressor tries all three sources and keeps the one with the lowest error
plus $\lambda$ times bits (Equation~\ref{eq:qwen-rate-distortion}). Before
this comparison, a source whose error exceeds that of the best-fitting source
by more than a fixed margin is excluded, even if it costs fewer bits. Appendix~\ref{app:lowrank} measures what
fitting one basis to the whole joined row gains over xKV.

\paragraph{(3) Choose Rank and Precision.}
Directions differ in how much of the cache they explain, so the
compressor chooses how finely to round each and how many to keep (the rank).
We describe the rounding first. Each direction $j$ gets a step $\delta_j$,
the spacing of the grid that stage (5) rounds to. The step is the direction's spread (the
standard deviation of its coefficients over the request) times a step factor
taken from a fixed list. The compressor picks the step factor with the lowest
estimated error plus $\lambda$ times bits
(Equation~\ref{eq:qwen-rate-distortion}); the estimate for each step factor is
precomputed. Strong directions end up with steps that are fine relative to
their spread, weak ones with coarse steps. The rank follows from the same
rule. Directions are ordered from strongest to weakest, and every direction
from the first one whose error reduction is less than $\lambda$ times its
bits is dropped (panel 3). The rank, and so the number of
entries of $\mathbf{z}_t$, therefore differs from request to request.

\paragraph{(4) Predict Across Tokens.}
The compressor forms a prediction $\mathbf{p}_t$ of $\mathbf{z}_t$
from four earlier tokens: the previous two, and two matched tokens $m_t$ and
$m'_t$ whose coefficients best explain what the previous two miss. It keeps
only the difference $\mathbf{d}_t=\mathbf{z}_t-\mathbf{p}_t$ (panel 4). The
prediction reads the earlier tokens as the decompressor will restore them,
that is, after rounding (hence the hats in panel 4). A token must therefore
be rounded (stage (5)) before the next token is predicted, so stages (4) and
(5) run together, one token at a time.

\paragraph{(5) Quantize and Entropy-Code.}
Each entry $d_{t,j}$ of the difference is divided by its direction's
step and rounded to an integer,
$k_{t,j}=\operatorname{round}(d_{t,j}/\delta_j)$, which is stored. Most
integers are zero or small. An entropy coder, which spends fewer bits on frequent
values than on rare ones, then packs the integers without further loss
(panel 5). Appendix~\ref{app:token-pred} describes stages (4) and (5) in
detail.

\paragraph{(6) Patch Outlier Tokens.}
The compressor then measures each token's error $e_t$: how far its
keys and values, as restored from stages (2)--(5), are from the originals,
with each vector's error multiplied by its sensitivity weight. For the few
tokens whose $e_t$ is far above that of a typical token, it stores the
remaining error as an extra correction, the outlier patch (panel 6). Many
requests need no patch. Appendix~\ref{app:task-specific} describes the patch
and the tokens it selects.

\paragraph{Recurrent State.}
Each head's state matrix is stored in low-rank form, as the product of
two thin matrices (Appendix~\ref{app:state-rank}). Its rank and precision
follow the same rule as the KV cache, but with a smaller trade-off parameter
derived from $\lambda$, so that the state is kept more precise than the KV
cache. If the state's relative error would still exceed the KV cache's, the
parameter is adjusted until it does not.

\paragraph{Restoring the Cache.}
Restoration unpacks the integers, undoes the prediction, and maps the
coefficients back to joined rows. Dropping directions and rounding small
values to zero both make the restored vectors smaller in norm than the originals, so
each of the 16 vectors is rescaled until its root-mean-square over the
request matches the original's. The outlier patch is then added, and stage (1) is undone, which gives
keys and values. Last, each restored key is rescaled, head by head, toward
the root-mean-square key norm stored for that layer and head (key-norm restoration,
Appendix~\ref{app:lowrank}).

\FloatBarrier

\subsection{Joint Low-Rank Factorization Across Layers, Keys and Values}
\label{app:lowrank}

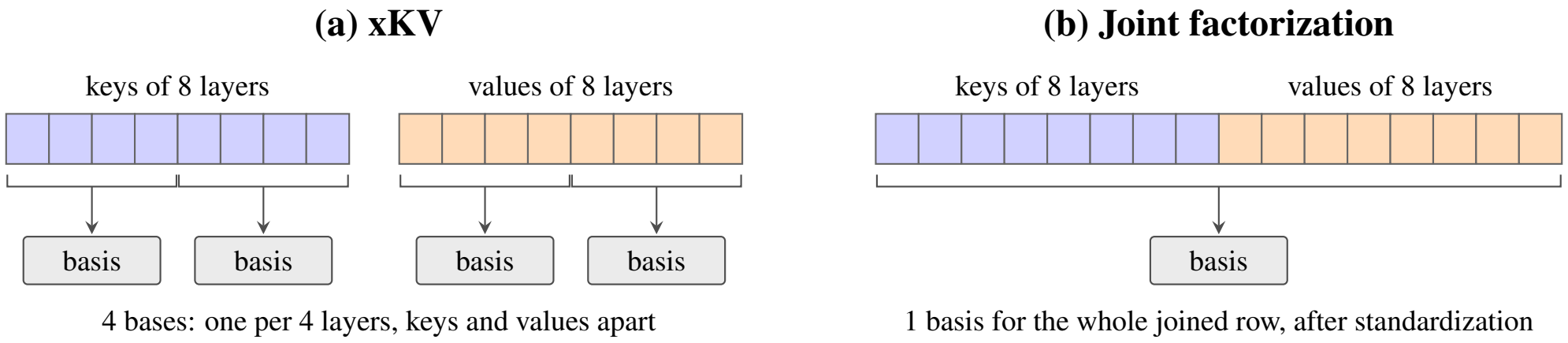
\begin{figure}[!htb]
\centering
\begin{tikzpicture}[x=1cm,y=1cm,font=\scriptsize,>=stealth]
\def\w{0.36}
\tikzset{kc/.style={draw=black!60,fill=blue!18,minimum width=\w cm,minimum height=0.42cm,inner sep=0pt},
         vc/.style={draw=black!60,fill=orange!28,minimum width=\w cm,minimum height=0.42cm,inner sep=0pt},
         bs/.style={draw=black!70,fill=black!8,rounded corners=1pt,minimum width=1.15cm,minimum height=0.4cm,inner sep=1pt}}
\node[font=\small\bfseries] at (2.95,1.55) {(a) xKV};
\foreach \i in {0,...,7} {
  \node[kc] at (\i*\w,0.6) {};
  \node[vc] at (3.3+\i*\w,0.6) {};
}
\node at (1.26,1.02) {keys of 8 layers};
\node at (4.56,1.02) {values of 8 layers};
\foreach \x/\l in {0/b1,1.44/b2,3.3/b3,4.74/b4} {
  \draw[black!70] (\x-0.17,0.3) -- (\x-0.17,0.2) -- (\x+1.25,0.2) -- (\x+1.25,0.3);
  \draw[->,black!70] (\x+0.54,0.2) -- (\x+0.54,-0.2);
  \node[bs] at (\x+0.54,-0.42) {basis};
}
\node at (2.95,-0.95) {4 bases: one per 4 layers, keys and values apart};
\begin{scope}[xshift=7.3cm]
\node[font=\small\bfseries] at (2.7,1.55) {(b) Joint factorization};
\foreach \i in {0,...,7} {
  \node[kc] at (\i*\w,0.6) {};
  \node[vc] at (2.88+\i*\w,0.6) {};
}
\node at (1.26,1.02) {keys of 8 layers};
\node at (4.14,1.02) {values of 8 layers};
\draw[black!70] (-0.17,0.3) -- (-0.17,0.2) -- (5.57,0.2) -- (5.57,0.3);
\draw[->,black!70] (2.7,0.2) -- (2.7,-0.2);
\node[bs] at (2.7,-0.42) {basis};
\node at (2.7,-0.95) {1 basis for the whole joined row, after standardization};
\end{scope}
\end{tikzpicture}
\caption{One token's cached keys and values in Qwen3.5-9B: eight
full-attention layers, each with a key and a value of 1,024 numbers.
(a) xKV fits a separate basis to each group of four layers, for keys and for
values. (b) The discovered compressor standardizes each of the 16 vectors (each entry's
mean removed, vector scaled to unit root-mean-square), joins all 16 into one joined
row of 16,384 numbers, and fits a single basis.
Table~\ref{tab:lowrank-ablation} reports (b) both without and with the
standardization.}
\label{fig:lowrank-compare}
\end{figure}

\textbf{Finding.} A low-rank factorization of the Qwen3.5-9B KV cache
retains far more accuracy when one basis covers every layer's keys and values
than when each group of layers gets its own basis (RULER at $16\times$,
Table~\ref{tab:lowrank-ablation}). The discovered compressor fits a single
basis per request to the joined row: the keys and values of all eight
full-attention layers, 16,384 numbers per token (stage (2),
Appendix~\ref{app:case-combine}). We call this the joint factorization. Keys
and values of different layers are correlated, so a joint basis stores the
directions they share once instead of once per layer. xKV, the cross-layer
baseline, stops short of this: it fits one basis per group of four layers,
keeps keys and values in separate matrices, and fits each basis to the raw
vectors (Figure~\ref{fig:lowrank-compare}).

\paragraph{Joint Factorization Alone.}
At $16\times$ compression of the KV cache, xKV reaches 46.7\% accuracy
and the joint factorization 86.5\% (Table~\ref{tab:lowrank-ablation}). The two
rows differ only in what one basis covers: four layers of keys, or of values,
for xKV; all eight layers of both for the joint factorization. Everything else
follows the xKV baseline. Both rows use the same held-out test examples, fit
the request's own basis, store the basis and the coefficients as 16-bit
floats, and count every stored byte. In both, the rank of a request follows
from the target size alone. The gap therefore comes from what one basis
covers.

\paragraph{Centering and Scaling Each Layer's Keys and Values Before Factorization.}
This step, which we call \emph{standardization}, raises accuracy at
$16\times$ from 86.5\% to 92.0\% (Table~\ref{tab:lowrank-ablation}). Before the basis is fitted, each
entry of the joined row is centered by subtracting its mean over the request's
tokens, and each layer's keys and each layer's values are divided by their
root-mean-square over the request. All 16 vectors then have zero mean and unit
scale, so the basis spends its directions on how tokens differ, and every
layer's keys and values count equally. The means and the 16 scales are stored
and put back exactly on restoration.

\paragraph{Key-Norm Restoration.}
\emph{Key-norm restoration} raises accuracy to 95.5\%, which is
99.5\% of the uncompressed score; its bytes are counted in the same $16\times$
(Table~\ref{tab:lowrank-ablation}). Qwen3.5-9B applies an RMSNorm to each
head's part of a key before caching it, so within one layer and head the
original keys all have nearly the same $L_2$ norm. Low-rank compression drops
directions, which makes the restored keys smaller in norm than the originals,
and keys with a smaller norm give smaller attention logits. To correct this,
the compressor stores one number for each layer and head, the root-mean-square
norm of its original keys (128 bytes per request), and after restoration
rescales each restored key toward that norm.

\paragraph{What This Shows.}
Widening what one basis covers recovers most of the accuracy that xKV
loses. Putting keys and values on one scale, then restoring key norms, recovers
most of the rest (Table~\ref{tab:lowrank-ablation}). The table isolates the low-rank
factorization, so it compares with xKV, which stores the same kind of
factors.

\begin{table}[!htb]
\centering
\small
\caption{RULER accuracy of Qwen3.5-9B at $16\times$ KV compression,
averaged over the 11 tasks. Retained is relative
to the uncompressed model (96.0) and computed from unrounded accuracies. Each
task has 64 examples, 704 in total. Each compression ratio is measured from the stored bytes, all of which are
counted. Each row is one run with greedy decoding.}
\label{tab:lowrank-ablation}
\begin{tabular}{@{}lcc@{}}
\toprule
Method ($16\times$) & Accuracy (\%) & Retained (\%) \\
\midrule
xKV (4 layers; keys and values apart) & 46.7 & 48.7 \\
Joint low-rank (8 layers; keys and values joined) & 86.5 & 90.1 \\
\quad + standardization (centering and scaling) & 92.0 & 95.9 \\
\quad + key-norm restoration & 95.5 & 99.5 \\
\bottomrule
\end{tabular}
\end{table}

\FloatBarrier

\subsection{Token Prediction and Entropy Coding}
\label{app:token-pred}

\begin{figure}[!htb]
\centering
\begin{tikzpicture}[x=1cm,y=1cm,font=\scriptsize,>=stealth]
\tikzset{tk/.style={draw=black!60,fill=white,inner sep=0pt,minimum width=0.3cm,minimum height=0.3cm},
         mc/.style={draw=black!50,fill=white,inner sep=0pt,minimum width=0.27cm,minimum height=0.2cm},
         gb/.style={draw=black!60,fill=black!12,inner sep=0pt,anchor=south,minimum width=0.2cm},
         ar/.style={->,black!70}}
\node[font=\scriptsize\bfseries,anchor=west] at (0,3.0) {(a) Coefficients};
\foreach \r in {0,...,10} \foreach \c in {0,...,5} \node[mc] at (0.75+\c*0.27,2.3-\r*0.2) {};
\foreach \c in {0,...,5} {
  \node[mc,fill=green!35] at (0.75+\c*0.27,2.3-2*0.2) {};
  \node[mc,fill=green!35] at (0.75+\c*0.27,2.3-5*0.2) {};
  \node[mc,fill=violet!30] at (0.75+\c*0.27,2.3-8*0.2) {};
  \node[mc,fill=violet!30] at (0.75+\c*0.27,2.3-9*0.2) {};
}
\draw[black,very thick] (0.615,0.2) rectangle (2.235,0.4);
\node[anchor=west] at (2.25,0.3) {$\mathbf{z}_t$};
\node at (1.425,2.55) {directions $j$};
\node[rotate=90] at (0.3,1.3) {tokens};
\draw[black!50,->] (0.5,2.4) -- (0.5,0.2);
\node at (1.425,-0.15) {one row per token};
\begin{scope}[shift={(3.0,0)}]
\node[font=\scriptsize\bfseries,anchor=west] at (0,3.0) {(b) Predict row $t$};
\foreach \i in {0,...,10} \node[tk] (t\i) at (0.3+\i*0.34,1.3) {};
\foreach \i in {2,5} \node[tk,fill=green!35] at (0.3+\i*0.34,1.3) {};
\foreach \i in {8,9} \node[tk,fill=violet!30] at (0.3+\i*0.34,1.3) {};
\node[tk,draw=black,very thick] at (0.3+10*0.34,1.3) {};
\draw[ar] (t2.north) to[bend left=30] (t10.north);
\draw[ar] (t5.north) to[bend left=30] (t10.north);
\draw[ar] (t8.south) to[bend right=45] (t10.south);
\draw[ar] (t9.south) to[bend right=60] (t10.south);
\node at (0.98,0.93) {$\hat{\mathbf{z}}_{m_t}$};
\node at (1.9,0.93) {$\hat{\mathbf{z}}_{m'_t}$};
\node at (2.95,0.55) {$\hat{\mathbf{z}}_{t-2},\hat{\mathbf{z}}_{t-1}$};
\node[anchor=west] at (3.9,1.3) {$\mathbf{z}_t$};
\node[anchor=west] at (0.05,2.5) {matched tokens: what the previous two miss};
\node[anchor=west] at (0.05,0.2) {previous two: gradual drift};
\draw[black!50,->] (0.1,-0.15) -- (3.8,-0.15) node[midway,below,inner sep=2pt,text=black] {tokens along the prompt};
\end{scope}
\begin{scope}[shift={(7.35,0)}]
\node[font=\scriptsize\bfseries,anchor=west] at (0,3.0) {(c) Rounding to the step $\delta_j$};
\foreach \k in {0,...,5} \draw[black!55,dashed] (0.4+\k*0.8,0.05) -- (0.4+\k*0.8,2.55);
\foreach \k/\l in {0/-2,1/-1,2/0,3/+1,4/+2} \node at (0.8+\k*0.8,-0.15) {$\l$};
\node[anchor=west] at (4.5,-0.15) {integer};
\draw[<->,black!70] (2.0,2.62) -- (2.8,2.62);
\node[anchor=west] at (2.85,2.62) {one step $\delta_j$};
\draw[black!50] (0.3,1.5) -- (4.5,1.5);
\foreach \i/\h in {0/0.1,1/0.16,2/0.24,3/0.32,4/0.4,5/0.46,6/0.5,7/0.52,8/0.5,9/0.46,10/0.4,11/0.32,12/0.24,13/0.16,14/0.1}
  \node[gb,minimum width=0.24cm,minimum height=\h cm] at (0.58+\i*0.26,1.5) {};
\node[anchor=west,align=left] at (4.55,1.85) {coefficients $z_{t,j}$:\\many integers};
\draw[black!50] (0.3,0.1) -- (4.5,0.1);
\foreach \i/\h in {4/0.05,5/0.18,6/0.55,7/0.95,8/0.55,9/0.18,10/0.05}
  \node[gb,fill=black!35,minimum width=0.24cm,minimum height=\h cm] at (0.58+\i*0.26,0.1) {};
\node[anchor=west,align=left] at (4.55,0.5) {differences $d_{t,j}$:\\mostly 0};
\end{scope}
\end{tikzpicture}
\caption{Token prediction and rounding. (a) After projection, the
request is a matrix of coefficients with one coefficient row $\mathbf{z}_t$
per token and one column per direction $j$; the colored and outlined rows are
those used in (b). (b) The same rows drawn along the prompt: row $t$
(outlined) is predicted from the rows of the previous two tokens (purple) and
of the two matched tokens $m_t$ and $m'_t$ (green), each as it will be
restored (hat). (c) Rounding maps every value inside one dashed interval, one
step $\delta_j$ wide, to the same integer. The differences $d_{t,j}$ fall
into fewer intervals than the coefficients $z_{t,j}$ would (schematic), so
most of them become 0, which the entropy coder stores in few bits.}
\label{fig:token-pred}
\end{figure}
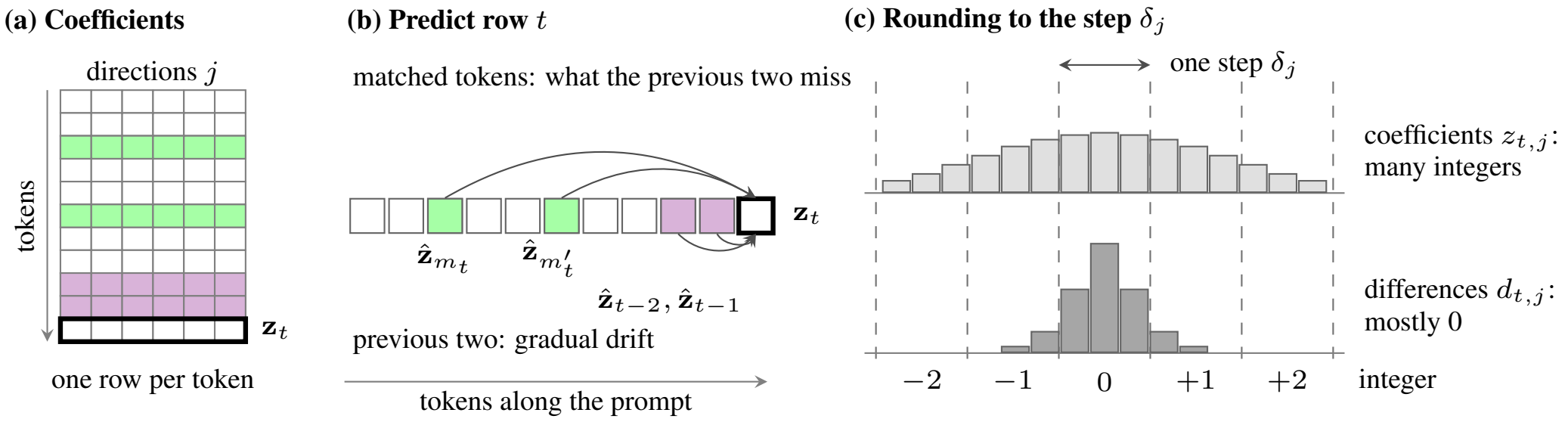

\textbf{Design.} Stages (4) and (5) of Figure~\ref{fig:qwen-pipeline}
rely on one observation: even after the projection of stage (2)
(Appendix~\ref{app:case-combine}), a token's coefficients can largely be
predicted from earlier tokens. The two stages work together. Prediction makes
the numbers to store small, and entropy coding turns small numbers into few
bits (Figure~\ref{fig:token-pred}).

\paragraph{Prediction.}
For each direction $j$, the prediction $p_{t,j}$ of the coefficient
$z_{t,j}$ and the difference $d_{t,j}$ are
\begin{equation}
p_{t,j} = \alpha_j\,\hat{z}_{t-1,j} + \alpha'_j\,\hat{z}_{t-2,j}
        + \beta_j\,\hat{z}_{m_t,j} + \beta'_j\,\hat{z}_{m'_t,j},
\qquad
d_{t,j} = z_{t,j} - p_{t,j},
\label{eq:qwen-token-prediction}
\end{equation}
where a hat again marks a value as the decompressor will have it,
here after the rounding described below, and $m_t$ and $m'_t$ are the two
tokens matched to token $t$. The four numbers $\alpha_j, \alpha'_j, \beta_j,
\beta'_j$ are the multipliers of direction $j$: they say how much of each of
the four earlier tokens goes into the prediction, and they are the same for
every token of the request. They are fitted by least squares, separately for
each direction, once every token's matches are fixed (next paragraph). The
four tokens play two roles
(Figure~\ref{fig:token-pred}(b)). \emph{The previous two tokens} capture the
smooth part: along a prompt, the cache usually drifts gradually from one
token to the next. \emph{The two matched tokens} capture what the previous two miss.
Sometimes a token's coefficients are close to those of a token further back.
The previous two tokens carry no information about that distant token; a
match does.

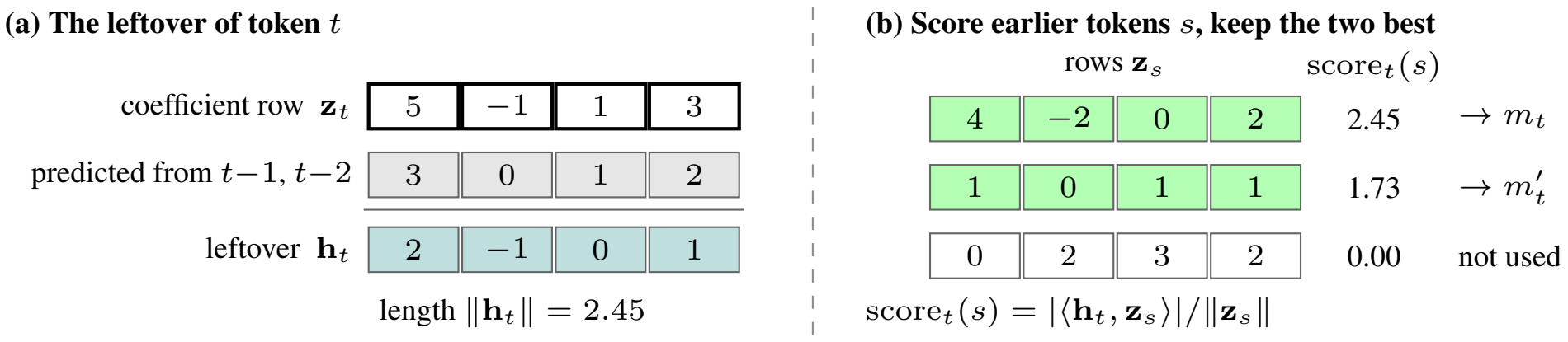
\begin{figure}[!htb]
\centering
\begin{tikzpicture}[x=1cm,y=1cm,font=\scriptsize,>=stealth]
\tikzset{cl/.style={draw=black!60,fill=white,inner sep=0pt,minimum width=0.72cm,minimum height=0.36cm},
         lab/.style={anchor=east,inner sep=1pt}}
\newcommand{\matchrow}[7]{\foreach \c/\v in {0/#4,1/#5,2/#6,3/#7} \node[cl,#3] at (#1+\c*0.75,#2) {$\v$};}
\node[font=\scriptsize\bfseries,anchor=west] at (0,2.75) {(a) The leftover of token $t$};
\node[lab] at (2.95,2.1) {coefficient row \ $\mathbf{z}_t$};
\matchrow{3.4}{2.1}{draw=black,thick}{5}{-1}{1}{3}
\node[lab] at (2.95,1.55) {predicted from $t{-}1$, $t{-}2$};
\matchrow{3.4}{1.55}{fill=black!10}{3}{0}{1}{2}
\draw[black!60] (3.0,1.27) -- (6.05,1.27);
\node[lab] at (2.95,0.95) {leftover \ $\mathbf{h}_t$};
\matchrow{3.4}{0.95}{fill=teal!25}{2}{-1}{0}{1}
\node[anchor=west] at (3.0,0.45) {length $\lVert\mathbf{h}_t\rVert = 2.45$};
\draw[black!45,dashed] (6.6,2.9) -- (6.6,0.2);
\begin{scope}[shift={(6.9,0)}]
\node[font=\scriptsize\bfseries,anchor=west] at (0,2.75) {(b) Score earlier tokens $s$, keep the two best};
\node at (2.125,2.42) {rows $\mathbf{z}_s$};
\node at (4.2,2.42) {$\mathrm{score}_t(s)$};
\matchrow{1.0}{2.0}{fill=green!30}{4}{-2}{0}{2}
\node at (4.2,2.0) {2.45};
\node[anchor=west] at (4.75,2.0) {$\rightarrow m_t$};
\matchrow{1.0}{1.45}{fill=green!30}{1}{0}{1}{1}
\node at (4.2,1.45) {1.73};
\node[anchor=west] at (4.75,1.45) {$\rightarrow m'_t$};
\matchrow{1.0}{0.9}{}{0}{2}{3}{2}
\node at (4.2,0.9) {0.00};
\node[anchor=west] at (4.75,0.9) {not used};
\node[anchor=west] at (0.0,0.45) {$\mathrm{score}_t(s)=\lvert\langle\mathbf{h}_t,\mathbf{z}_s\rangle\rvert/\lVert\mathbf{z}_s\rVert$};
\end{scope}
\end{tikzpicture}
\caption{Finding the matches of one token, on a small example with
four directions and three of the earlier tokens. (a) Subtracting what the
previous two tokens predict (gray) from $\mathbf{z}_t$ (outlined) leaves the
leftover $\mathbf{h}_t$ (teal). (b) Every earlier token $s$ is scored by how
much of the leftover its row could remove
(Equation~\ref{eq:qwen-match-score}). The first row could remove all of the
leftover, the second part of it, the third none. The two rows with the highest scores
(green) become the matches $m_t$ and $m'_t$. The numbers are illustrative.}
\label{fig:token-match}
\end{figure}

\paragraph{How the Matches Are Found.}
A match for token $t$ is an earlier token whose coefficient row
resembles the part of $\mathbf{z}_t$ that the previous two tokens do not
predict. The search runs once per request, before any token is rounded, so it
reads original coefficients only (no hats). It has three parts
(Figure~\ref{fig:token-match}).

\emph{The leftover.} The compressor predicts $\mathbf{z}_t$ from
tokens $t-1$ and $t-2$ only, using two numbers per direction that are fitted
for the search and then discarded, and subtracts that prediction from
$\mathbf{z}_t$. What remains is the leftover $\mathbf{h}_t$
(Figure~\ref{fig:token-match}(a)).

\emph{The score.} For an earlier token $s$, the compressor asks how
much of the leftover the row $\mathbf{z}_s$ could remove, if it were scaled by
the best single number and subtracted. The length of the removed part is the
score of $s$,
\begin{equation}
\mathrm{score}_t(s) = \frac{\lvert\langle\mathbf{h}_t,\mathbf{z}_s\rangle\rvert}{\lVert\mathbf{z}_s\rVert}.
\label{eq:qwen-match-score}
\end{equation}
The score depends on the pattern of $\mathbf{z}_s$ across the
directions, not on its length. In Figure~\ref{fig:token-match}(b), the first
row has the same pattern as the leftover at twice the length, so it could
remove the leftover entirely, and its score equals the leftover's length. The
third row has an unrelated pattern and scores zero. Before scoring, every
entry of $\mathbf{h}_t$ and $\mathbf{z}_s$ is divided by its direction's
spread, so that all directions contribute on the same scale;
Equation~\ref{eq:qwen-match-score} is applied to the scaled entries.

\emph{The two matches.} The two tokens with the highest scores are
$m_t$ and $m'_t$. The compressor stores how many tokens back each one lies.
One pair is chosen per token and serves all of its directions. Only tokens of
the same segment, up to a fixed distance back, are scored: the prompt is cut
into equal consecutive segments that are compressed independently, so that
they can be restored in parallel. The search reads the coefficients and
nothing else; the compressor never sees the prompt's text.

\paragraph{Quantization.}
Each difference is divided by its direction's step $\delta_j$
(stage (3)) and rounded to the nearest integer,
$k_{t,j} = \operatorname{round}(d_{t,j}/\delta_j)$. Every difference within
half a step of zero thus becomes the integer 0, the next ones $\pm1$, and so
on (Figure~\ref{fig:token-pred}(c)). How many distinct integers occur depends on
how wide the distribution of the values is compared with the step. Prediction
narrows it, so at the same step the differences fall into fewer intervals
than the coefficients would. For a weak direction the chosen step is wider
than the direction's spread, so nearly all of its differences become 0 and
only its occasional large values cost bits; a strong direction gets a finer
step relative to its spread and uses more integers.

The restored coefficient is
$\hat{z}_{t,j} = p_{t,j} + \delta_j\,\tilde{k}_{t,j}$, where $\tilde{k}_{t,j}$
is $k_{t,j}$ with each nonzero value moved toward zero by a small shift. The
reason is that the differences are denser near zero. Those that round to
$+1$, for example, lie mostly in the lower half of their interval, so their
average is a better stand-in than the middle of the interval. One shift is
fitted on the request for each group of directions that share a frequency
table (see Entropy Coding), and it is stored.

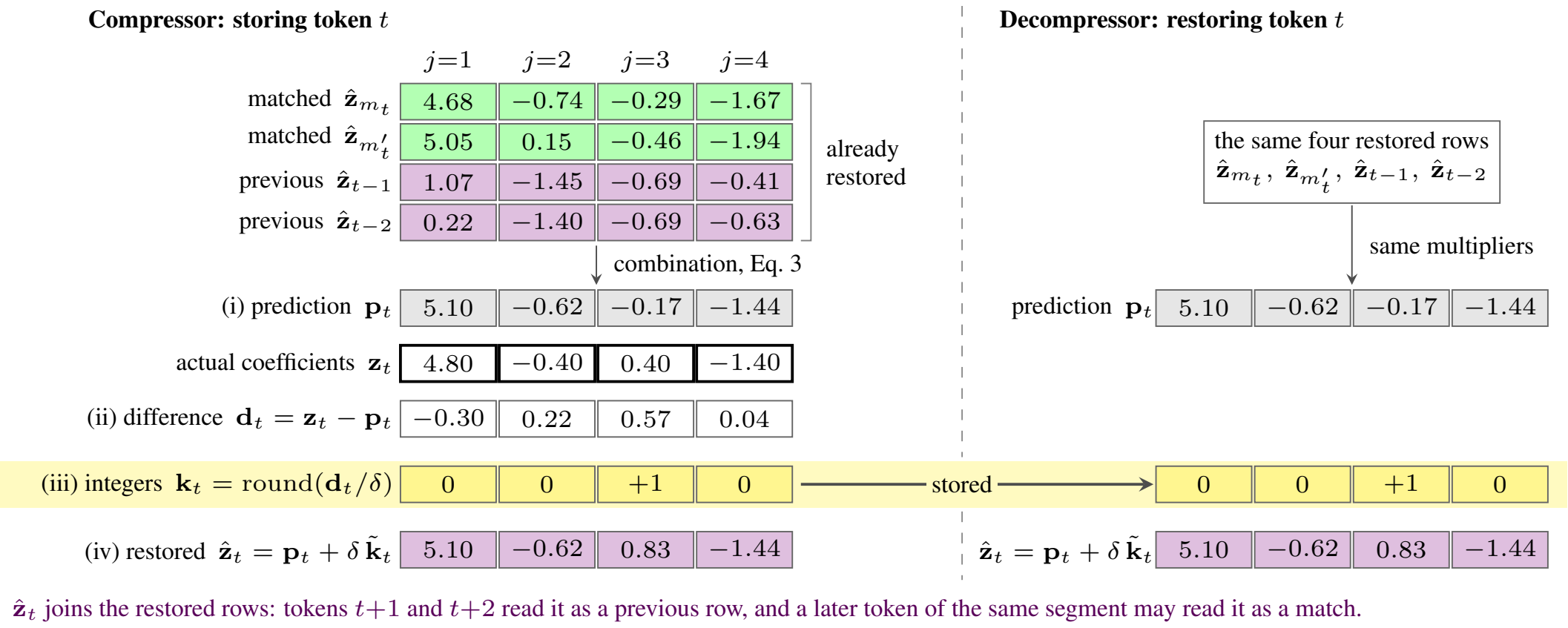
\begin{figure}[!htb]
\centering
\resizebox{\linewidth}{!}{%
\begin{tikzpicture}[x=1cm,y=1cm,font=\scriptsize,>=stealth]
\tikzset{cl/.style={draw=black!60,fill=white,inner sep=0pt,minimum width=0.95cm,minimum height=0.36cm},
         ar/.style={->,black!70},
         lab/.style={anchor=east,inner sep=1pt}}
\newcommand{\tokrow}[7]{\foreach \c/\v in {0/#4,1/#5,2/#6,3/#7} \node[cl,#3] at (#1+\c*0.98,#2) {$\v$};}
\node[font=\scriptsize\bfseries,anchor=west] at (0,5.55) {Compressor: storing token $t$};
\foreach \c in {0,...,3} \node at (3.7+\c*0.98,5.15) {\pgfmathtruncatemacro{\j}{\c+1}$j{=}\j$};
\node[lab] at (3.2,4.75) {matched \ $\hat{\mathbf{z}}_{m_t}$};
\tokrow{3.7}{4.75}{fill=green!30}{4.68}{-0.74}{-0.29}{-1.67}
\node[lab] at (3.2,4.35) {matched \ $\hat{\mathbf{z}}_{m'_t}$};
\tokrow{3.7}{4.35}{fill=green!30}{5.05}{0.15}{-0.46}{-1.94}
\node[lab] at (3.2,3.95) {previous \ $\hat{\mathbf{z}}_{t-1}$};
\tokrow{3.7}{3.95}{fill=violet!25}{1.07}{-1.45}{-0.69}{-0.41}
\node[lab] at (3.2,3.55) {previous \ $\hat{\mathbf{z}}_{t-2}$};
\tokrow{3.7}{3.55}{fill=violet!25}{0.22}{-1.40}{-0.69}{-0.63}
\draw[black!50] (7.2,4.93) -- (7.3,4.93) -- (7.3,3.37) -- (7.2,3.37);
\node[anchor=west,align=left] at (7.33,4.15) {already\\restored};
\draw[ar] (5.17,3.32) -- (5.17,2.93);
\node[anchor=west] at (5.22,3.12) {combination, Eq.~\ref{eq:qwen-token-prediction}};
\node[lab] at (3.2,2.7) {(i) prediction \ $\mathbf{p}_t$};
\tokrow{3.7}{2.7}{fill=black!10}{5.10}{-0.62}{-0.17}{-1.44}
\node[lab] at (3.2,2.15) {actual coefficients \ $\mathbf{z}_t$};
\tokrow{3.7}{2.15}{draw=black,thick}{4.80}{-0.40}{0.40}{-1.40}
\node[lab] at (3.2,1.6) {(ii) difference \ $\mathbf{d}_t=\mathbf{z}_t-\mathbf{p}_t$};
\tokrow{3.7}{1.6}{}{-0.30}{0.22}{0.57}{0.04}
\node[lab] at (3.2,0.3) {(iv) restored \ $\hat{\mathbf{z}}_t=\mathbf{p}_t+\delta\,\tilde{\mathbf{k}}_t$};
\tokrow{3.7}{0.3}{fill=violet!25}{5.10}{-0.62}{0.83}{-1.44}
\fill[yellow!30] (-0.75,0.72) rectangle (14.8,1.18);
\node[lab] at (3.2,0.95) {(iii) integers \ $\mathbf{k}_t=\mathrm{round}(\mathbf{d}_t/\delta)$};
\tokrow{3.7}{0.95}{fill=yellow!55}{0}{0}{+1}{0}
\draw[black!45,dashed] (8.8,5.7) -- (8.8,1.22);
\draw[black!45,dashed] (8.8,0.68) -- (8.8,0.0);
\draw[ar,thick] (7.2,0.95) -- (10.7,0.95);
\node[fill=yellow!30,inner sep=1.5pt] at (8.8,0.95) {stored};
\node[font=\scriptsize\bfseries,anchor=west] at (9.05,5.55) {Decompressor: restoring token $t$};
\node[draw=black!60,fill=white,align=center,inner sep=3pt] (same) at (12.67,4.15) {the same four restored rows\\$\hat{\mathbf{z}}_{m_t},\ \hat{\mathbf{z}}_{m'_t},\ \hat{\mathbf{z}}_{t-1},\ \hat{\mathbf{z}}_{t-2}$};
\draw[ar] (12.67,3.72) -- (12.67,2.93);
\node[anchor=west] at (12.72,3.3) {same multipliers};
\node[lab] at (10.75,2.7) {prediction \ $\mathbf{p}_t$};
\tokrow{11.2}{2.7}{fill=black!10}{5.10}{-0.62}{-0.17}{-1.44}
\tokrow{11.2}{0.95}{fill=yellow!55}{0}{0}{+1}{0}
\node[lab] at (10.75,0.3) {$\hat{\mathbf{z}}_t=\mathbf{p}_t+\delta\,\tilde{\mathbf{k}}_t$};
\tokrow{11.2}{0.3}{fill=violet!25}{5.10}{-0.62}{0.83}{-1.44}
\node[anchor=west,violet!70!black] at (-0.75,-0.3) {$\hat{\mathbf{z}}_t$ joins the restored rows: tokens $t{+}1$ and $t{+}2$ read it as a previous row, and a later token of the same segment may read it as a match.};
\end{tikzpicture}}
\caption{The prediction loop for one token, on a small example with
four directions that all use the step $\delta=1$ and no shift toward zero, so
$\tilde{\mathbf{k}}_t=\mathbf{k}_t$. \emph{Compressor:} (i) the prediction
$\mathbf{p}_t$ (gray) combines four rows that are already restored, each times
its multiplier (Equation~\ref{eq:qwen-token-prediction}; multipliers not
shown): the rows of the two matched tokens (green) and of the previous two
(purple). Here token $t$ repeats content from further back, the case the
matches exist for: the matched rows resemble $\mathbf{z}_t$ (outlined) and the
previous rows do not. (ii) The difference from the actual coefficients is
small, so (iii) it rounds mostly to zeros. Only these integers (yellow) are
stored. (iv) The restored row is what later tokens read; it is purple because
it becomes a previous row for token $t{+}1$. \emph{Decompressor:} it holds
the same four restored rows and the same multipliers, so it forms the same
$\mathbf{p}_t$, adds the stored integers, and obtains the same
$\hat{\mathbf{z}}_t$. The example matrix is synthetic; the matches, the
multipliers and every value shown were computed from it with the compressor's
procedure.}
\label{fig:token-loop}
\end{figure}

\paragraph{One Token at a Time.}
Each prediction reads restored coefficients, and a coefficient is
restored only after its own difference has been rounded. The compressor
therefore walks along the prompt and finishes one token before it starts the
next (Figure~\ref{fig:token-loop}). For token $t$ it (i) forms the prediction
$\mathbf{p}_t$ from the restored coefficients of tokens $t-1$, $t-2$, $m_t$
and $m'_t$, all of which precede $t$; (ii) takes the difference
$\mathbf{d}_t=\mathbf{z}_t-\mathbf{p}_t$; (iii) rounds it to the integers
$\mathbf{k}_t$, which are stored; and (iv) restores
$\hat{\mathbf{z}}_t$ as above, for later tokens to read. The decompressor runs the same loop without (ii)
and (iii): it reads $\mathbf{k}_t$ from storage, forms the same
$\mathbf{p}_t$, and obtains the same $\hat{\mathbf{z}}_t$. Because both sides
predict from the same restored values, rounding errors do not accumulate
along the prompt. The first tokens of each segment have no earlier tokens and
are predicted from zero.

\paragraph{Entropy Coding.}
After prediction and rounding, the integers $k_{t,j}$ are concentrated
on zero and the integers next to it. The entropy coder spends on each integer a number of
bits that follows how often it occurs: a value that occurs with probability
$\pi$ costs about $\log_2(1/\pi)$ bits, so a very frequent 0 costs well under
one bit. Directions with the same step factor share one table of frequencies,
which is measured on the request and stored with it. The same coder packs
everything else that is stored as integers: the basis, the outlier patch and
the recurrent state.

\paragraph{What Stages (4) and (5) Store.}
The two stages store four things: the coded integers and their
frequency tables; for each direction, its step and its four multipliers; the
shifts, one per group of directions that share a frequency table; and, for
each token, the distances back to its two matches. The decompressor does not
repeat the search.

\FloatBarrier

\subsection{Token Protection on RULER}
\label{app:task-specific}

The Qwen3.5-9B RULER compressor stores an extra correction, the outlier patch,
for the few tokens with the largest reconstruction error.
This is related to query-agnostic and outlier-based token eviction~\citep{kim2025kvzip,datta2026manifoldkv}; the discovered policy differs in that it stores every token and spends extra bits only on the outliers, instead of dropping the rest.

\begin{figure}[!htb]
\centering
\includegraphics[width=\linewidth]{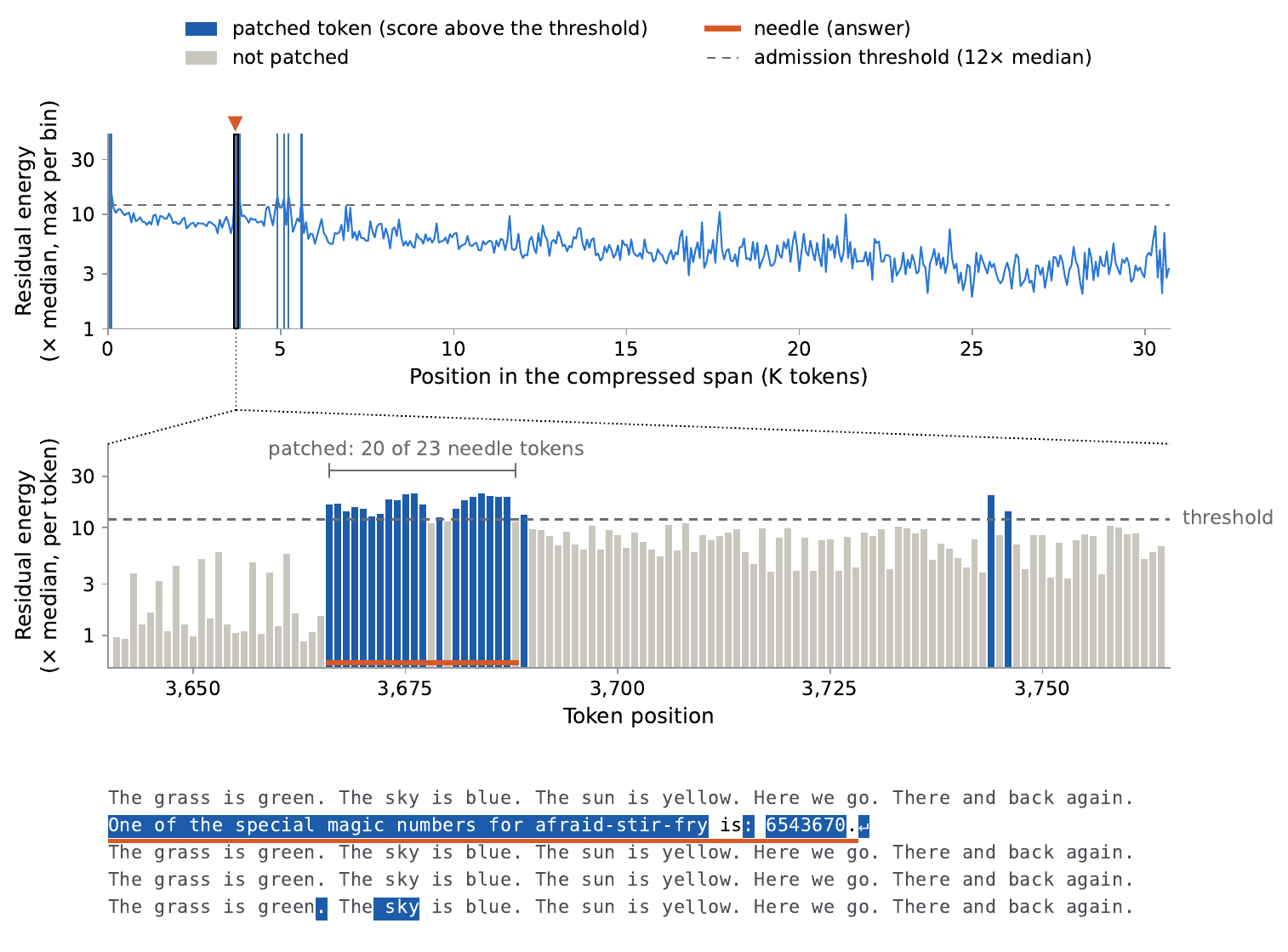}
\caption{The outlier patch on one single-needle example. Top: the
whole span. Middle: token errors $e_t$ around the needle. Bottom: the same tokens as
text, with patched tokens filled and the needle underlined.}
\label{fig:qwen-patch-needle}
\end{figure}

\paragraph{How the Patch Works.}
Let $\mathbf{u}_{t,b}$ be vector $b$ of token $t$, the key or the
value of one of the 8 full-attention layers
(Appendix~\ref{app:case-combine}). The tokens $t$ run over the
compressed span, the part of the prompt whose cache is compressed. The
compressor standardizes each vector as in stage (1) of
Appendix~\ref{app:case-combine}: it subtracts each entry's average over the
span's tokens (the vector $\boldsymbol{\mu}_b$, which is stored), divides the
vector by its root-mean-square $s_b$, and multiplies it by its sensitivity
weight $w_b$. It joins each token's 16 vectors into the joined row $\mathbf{x}_t$
of $D = 16{,}384$ numbers and projects it onto the basis
$\hat{\boldsymbol{\Phi}}$, exactly as the decompressor will rebuild that basis
from storage, with each direction scaled to unit length. The resulting
coefficients, one number per direction, then pass through stages (4) and (5),
which we write as $Q$. The basis is the one kept for the request, the best of
the three sources of stage (2); the patch is computed for each source when the
three are compared:
\begin{equation}
\mathbf{x}_{t,b} = \frac{w_b}{s_b}\bigl(\mathbf{u}_{t,b} - \boldsymbol{\mu}_b\bigr),
\qquad
\hat{\mathbf{x}}_{t,b} = g_b \bigl[\, Q\bigl(\mathbf{x}_t \hat{\boldsymbol{\Phi}}^{\top}\bigr)\, \hat{\boldsymbol{\Phi}} \,\bigr]_b,
\qquad
\mathbf{r}_t = \mathbf{x}_t - \hat{\mathbf{x}}_t .
\end{equation}
Here $Q$ stands for everything applied to the coefficients: the
prediction from earlier tokens, the rounding, and the shift toward zero
(Appendix~\ref{app:token-pred}). The gain $g_b$ is one factor per $b$ that
rescales the restored vector so that its root-mean-square matches the
original's, and $\hat{\mathbf{x}}_t$ is the restored joined row before the
patch. When the cache is restored, the patch is added after this
gain is applied and before the key-norm restoration, which moves each restored key's norm
partway toward a stored target norm.
The squared sensitivity weight $w_b^2$ is proportional to the
sensitivity of vector $b$, measured offline as the change in model output
when noise is added to that layer's keys (or values) alone, and floored at a tenth of the largest. The
compressor ranks the tokens by their error $e_t$ (``residual energy'' in
Figure~\ref{fig:qwen-patch-needle}), taken before the patch and the key-norm
restoration: each vector's squared residual, multiplied by $s_b^2$, summed over
$b$. This equals the squared error of the token's restored keys and values,
with each vector multiplied by $w_b^2$:
\begin{equation}
e_t = \sum_b s_b^2 \,\lVert \mathbf{r}_{t,b} \rVert^2
    = \sum_b w_b^2 \,\lVert \mathbf{u}_{t,b} - \hat{\mathbf{u}}_{t,b} \rVert^2 ,
\end{equation}
where $\hat{\mathbf{u}}_{t,b} = \boldsymbol{\mu}_b + (s_b/w_b)\,\hat{\mathbf{x}}_{t,b}$
is the restored vector before the patch.
The patched set $\mathcal{P}$ holds the tokens whose $e_t$ exceeds
$\kappa = 12$ times the median over the span's $T$ tokens, capped at the
$N = \operatorname{round}(\rho T)$ highest, with $\rho = 1.25\%$:
\begin{equation}
\mathcal{P} = \operatorname{top}_N \bigl\{\, t : e_t > \kappa \cdot \operatorname{median}_{s}\, e_s \,\bigr\}.
\end{equation}
For each $t \in \mathcal{P}$, the compressor stores the position $t$,
the token's own rounding step $\Delta_t$, and the residual rounded to
integers, $\mathbf{q}_t$. The integers are packed by the entropy coder of
stage (5). Each run of 256 entries (one head's part of a vector) forms a group,
and groups are sorted into classes by how large their residual is relative to
$\Delta_t$; each class has its own table of frequencies, and each group's
class is stored with the patch. When the cache is restored, the patch is added back to
$\hat{\mathbf{x}}_t$:
\begin{equation}
\mathbf{q}_t = \operatorname{round}\bigl(\mathbf{r}_t / \Delta_t\bigr),
\qquad
\Delta_t = \eta \, \frac{\lVert \mathbf{r}_t \rVert}{\sqrt{D}},
\qquad
\tilde{\mathbf{x}}_t = \hat{\mathbf{x}}_t + \Delta_t \mathbf{q}_t .
\end{equation}
The constant $\eta$ starts at the value for which the standard
estimate for evenly spaced rounding (an average squared error of one twelfth
of the squared step per value) makes the patch error
$\sum_{t \in \mathcal{P}} \lVert \Delta_t \mathbf{q}_t - \mathbf{r}_t \rVert^2$
equal $\epsilon_\ell$. Here $\epsilon_\ell$ is the total error that an
$\ell$-bit reference quantizer makes on the same residuals $\mathbf{r}_t$,
$t \in \mathcal{P}$; this quantizer rounds each value to one of $2^\ell$
evenly spaced levels, with its own step for each group of 256 entries of a
token. The compressor shrinks $\eta$ by 10\% at a time only if the measured
patch error exceeds $\epsilon_\ell$, which never happens on the 11
development caches the proposer captured, one per RULER task. The reference width is $\ell = 4$ bits. The compressor also tests 2 and 8 bits
with the trade-off parameter $\lambda$ of Appendix~\ref{app:case-combine}. For
each patched token and width, it compares the error reduction, $\lVert \mathbf{r}_t \rVert^2$ minus
the reference quantizer's error on $\mathbf{r}_t$ (both on the joined row,
without the factor $s_b^2$ of $e_t$), with $\lambda$ times the size of a plain
fixed-width field: $\ell$ bits per entry plus a 16-bit step per 256 entries,
not the bits the patch takes after entropy coding. At the reported $\lambda$
no patched token's reduction exceeds that amount at any width, so $\ell$
stays 4.
When the cache is restored, each nonzero integer of $\mathbf{q}_t$ is also
shifted toward zero by a fitted fraction of a step (less than one half),
one fraction per class, as for the coefficients
(Appendix~\ref{app:token-pred}). If no
token clears the threshold, the request carries no patch. The error
$e_t$ reads only
the cached keys and values of the compressed span; the question lies in the
uncompressed remainder of the prompt.

\paragraph{The Patch Lands on the Needle.}
Figure~\ref{fig:qwen-patch-needle} shows one \texttt{niah\_single\_1} example.
The haystack repeats five sentences, and the needle is the only line that breaks
the pattern. The patch admits 72 of 30,720 tokens (0.23\%) and covers 20 of the
23 needle tokens, including the key and every digit of the answer. The three it
misses (``is'', a space, and the final period) have errors just under the threshold.
The best needle token ranks 6th. Of the other 52 patched tokens, 38 lie in the
system prompt and instructions at the start of the span, 5 in the first two
haystack lines right after them, 4 within about 110 tokens after the needle,
and 5 elsewhere in the haystack.

\FloatBarrier

\subsection{Low-Rank Recurrent State}
\label{app:state-rank}

Three of the four models (Table~\ref{tab:models}) keep a recurrent state, a
fixed-size memory matrix per head, beside the KV cache: Mamba2 in
Nemotron-3.5-L-30B (64$\times$128 per head), Gated
DeltaNet~\citep{yang2025gateddeltanet} in Qwen3.5-9B, and Kimi Delta Attention
(KDA)~\citep{kimiteam2025kimilinearexpressiveefficient} in Ling-3.0-tiny (both
128$\times$128 per head). KV-only compressors leave this state uncompressed,
which caps whole-cache compression (Figure~\ref{fig:whole-cache}).

\paragraph{Prevalence.}
The discovered compressors often store each head's state in low-rank form, as
the product of two thin matrices. This holds for the best compressor of each
Nemotron-3.5-L-30B campaign that met its accuracy floor, of each of the six
Qwen3.5-9B campaigns we inspected, and of the two Ling-3.0-tiny campaigns that
compress the state most. Across these compressors, the mean stored rank
(directions kept per head) ranges from about one to 16; individual heads keep
between zero and 64.

\begin{figure}[!htb]
\centering
\includegraphics[width=0.5\linewidth]{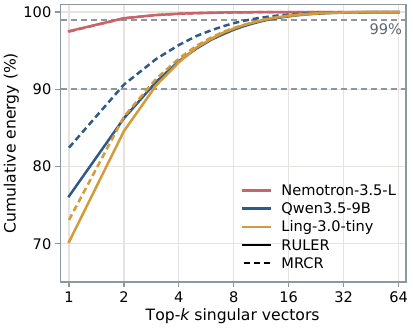}
\caption{Share of each head's recurrent-state energy held by its top $k$
singular vectors, median over heads. Every median exceeds 99.9\% at $k=64$.}
\label{fig:state-rank-spectrum}
\end{figure}

\paragraph{Spectrum.}
Figure~\ref{fig:state-rank-spectrum} shows how much of each head's energy its
top $k$ singular vectors hold: a head's energy is the sum of its squared
singular values, and its top $k$ singular vectors are the $k$ directions of
the state matrix that hold the most of it.
In Nemotron-3.5-L-30B, one direction holds 97.5\% of the
median head's energy and two hold 99\%. In Qwen3.5-9B and Ling-3.0-tiny, one
direction holds 70--82\%; the median head needs two to three directions to reach
90\% and 10--13 to reach 99\%. Each model's RULER and MRCR curves differ by at
most 6.3 points.

\begin{figure}[!htb]
\centering
\includegraphics[width=\linewidth]{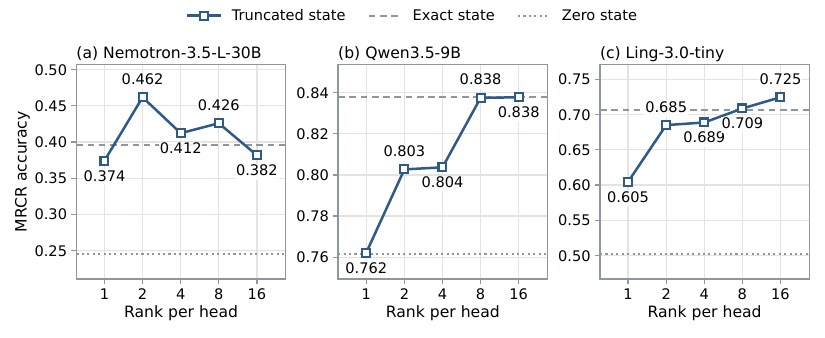}
\caption{MRCR accuracy (as a fraction) when only the recurrent state is truncated to rank $k$.}
\label{fig:state-rank-accuracy}
\end{figure}

\paragraph{Effect of Rank on Accuracy.}
Figure~\ref{fig:state-rank-accuracy} isolates the effect of state rank. On
MRCR, we run the prompt to the end of the span the serving engine compresses,
replace each head's state by its best rank-$k$ approximation (the closest
matrix built from its top $k$ singular vectors, $k \in \{1, 2, 4, 8, 16\}$)
or by zeros, then process the rest of the prompt with the KV cache and
convolution state exact and generate the answer greedily.

Discarding the state entirely is costly: a zero state lowers accuracy by 15
points on Nemotron-3.5-L-30B, 20 on Ling-3.0-tiny, and 8 on Qwen3.5-9B. A
single direction brings Nemotron-3.5-L-30B to within 2 points of the exact
state, but leaves Qwen3.5-9B and Ling-3.0-tiny 8 and 10 points below it. From
rank two on, every model stays within $-4$ to $+7$ points of the exact state,
and Qwen3.5-9B and Ling-3.0-tiny match it by rank eight. On RULER, a zero state moves Ling-3.0-tiny by
$+1$ point, and five Qwen3.5-9B compressors with the same KV payload (within
0.012\%) and states ranging from one value per head to a mean rank of 8 differ
by at most 1.4 points.

\section{Compression Ratio Accounting}
\label{app:ratio}

Every compression ratio in this paper is original bytes divided by stored
bytes, summed over all prefixes cached during an evaluation run. Stored bytes
include the compressed payload and everything needed to reconstruct it:
per-prefix metadata, tensors shared across prefixes (such as a fitted basis),
and the persistent decompression workspace. Shared tensors and the workspace
are charged once per run. We report two ratios.

\paragraph{KV Ratio.}
Original full-attention KV bytes divided by the KV payload plus all metadata,
shared tensors, and workspace. Both sides count full-attention KV only, and
all shared overhead is charged to KV, including any part that serves other
state. This is the ratio in Figure~\ref{fig:kv-main}, and the one comparable with the baselines, which
compress only KV.

\paragraph{Whole-Cache Ratio.}
All cached state divided by all stored bytes. Both sides add the recurrent
state, the sliding-window KV, and the convolution state of hybrid models. The
framework keeps the convolution state losslessly and never passes it to
\texttt{compress()}, so it is stored at $1\times$. This is the ratio in
Figure~\ref{fig:whole-cache}.

\paragraph{Why the Whole-Cache Ratio Is Lower.}
Table~\ref{tab:ratio-example} works through the Qwen3.5-9B RULER compressor
with the highest KV ratio. Its recurrent state compresses even better than its
KV ($488\times$ against $364\times$ on payload alone), so adding it does not
lower the ratio: KV and recurrent state together reach $296.8\times$. The drop
to $222.6\times$ comes from the convolution state. It is 0.1\% of the original
bytes but, stored raw, 25\% of the stored bytes.

\begin{table}[htp]
\centering
\small
\caption{Byte accounting for the Qwen3.5-9B RULER compressor with the highest
KV ratio, summed over the RULER evaluation requests (GB $=10^9$ bytes).}
\label{tab:ratio-example}
\begin{tabular}{lrr}
\toprule
Component & Original (GB) & Stored (GB) \\
\midrule
Full-attention KV & 1399.82 & 3.846 \\
Recurrent (GDN) state & 70.87 & 0.145 \\
Convolution state (lossless) & 1.66 & 1.661 \\
Per-prefix metadata & -- & 0.198 \\
Shared tensors & -- & 0.134 \\
Decompression workspace & -- & 0.631 \\
\midrule
Total & 1472.35 & 6.616 \\
\bottomrule
\end{tabular}

\vspace{6pt}
\begin{tabular}{lr}
\toprule
Ratio & Value \\
\midrule
KV payload only: $1399.82 / 3.846$ & $364.0\times$ \\
KV ratio: $1399.82 / (3.846 + 0.198 + 0.134 + 0.631)$ & $291.1\times$ \\
KV and recurrent state: $1470.69 / 4.955$ & $296.8\times$ \\
Whole cache: $1472.35 / 6.6156$ & $222.6\times$ \\
\bottomrule
\end{tabular}
\end{table}

\clearpage
\section{Evaluation Details}
\label{app:compression}

We report the per-task scores behind Figure~\ref{fig:kv-main}, organized
by model.

\paragraph{Evaluation Protocol.}
We split the dataset into three disjoint sets:
\begin{itemize}
\item \emph{Development}: the first 16 examples, reserved for the
label-stripped samples placed in the proposer workspace.
\item \emph{Validation}: half of the remaining examples. The search loop
scores candidate compressors on this set to obtain the search reward, and the top-1 compressor is selected
on it.
\item \emph{Test}: the other half, held out. No proposer session, search-loop
evaluation, or selection step uses these examples or the model outputs on them.
The final evaluations of both the searched compressors and the
baselines are measured on this set.
\end{itemize}

\paragraph{RULER.}
Tables~\ref{tab:curve-kv-ruler-qwen}--\ref{tab:curve-kv-ruler-gemma} report
RULER per-task accuracy, one model per table. For \textsc{AutoCache}, each table gives the top-1
searched compressor, the labeled point in Figure~\ref{fig:kv-main}. S1--S3 are
single-needle tasks; MK1--MK2, MV, and MQ are multi-key, multi-value, and
multi-query tasks. VT denotes variable tracking, CWE common words, and QA1--QA2
question answering. Every row (the uncompressed model, each baseline at its
fixed published setting, and the \textsc{AutoCache} compressor) is scored on
the same test examples. Decoding is greedy, and Avg.\ is the macro average
of the 11 per-task accuracies.

\paragraph{Table Conventions.}
The tables report absolute accuracy (\%). Within each method,
rows are ordered by measured KV compression ratio (KV CR); bold KV CR marks
the point in Figure~\ref{fig:kv-main}. Baseline labels give bit width (b) or
target compression ratio ($\times$). KIVI uses groups of 32, xKV uses groups
of 4, and KVTC uses its online basis. Shaded rows are \textsc{AutoCache}.

\begingroup
\captionsetup{font=small,skip=6pt,hypcap=false}
\setlength{\tabcolsep}{2.9pt}
\renewcommand{\arraystretch}{1.0}
\noindent\begin{minipage}{\linewidth}
\centering\footnotesize
\captionof{table}{RULER-32K: Qwen3.5-9B. Per-task accuracy (\%) at each KV compression ratio.}
\label{tab:curve-kv-ruler}
\label{tab:curve-kv-ruler-qwen}
\begin{tabular}{@{}lrrrrrrrrrrrrr@{}}
\toprule
 & & \multicolumn{7}{c}{Needle retrieval} & \multicolumn{4}{c}{Other tasks} & \\
\cmidrule(lr){3-9}\cmidrule(lr){10-13}
Method & KV CR & S1 & S2 & S3 & MK1 & MK2 & MV & MQ & VT & CWE & QA1 & QA2 & Avg. \\
\midrule
Uncompressed & 1.0$\times$ & 100.0 & 100.0 & 100.0 & 100.0 & 100.0 & 100.0 & 100.0 & 100.0 & 98.0 & 90.6 & 67.2 & 96.0 \\
\midrule
\rowcolor[HTML]{F5E4E5} \textsc{AutoCache} & \textbf{291.1}$\times$ & 100.0 & 100.0 & 89.1 & 100.0 & 92.2 & 99.6 & 100.0 & 100.0 & 89.5 & 76.6 & 60.9 & 91.6 \\
\midrule
KIVI 4b & 3.5$\times$ & 100.0 & 100.0 & 100.0 & 100.0 & 100.0 & 100.0 & 100.0 & 100.0 & 98.1 & 92.2 & 68.8 & 96.3 \\
KIVI 3b & 4.5$\times$ & 100.0 & 100.0 & 100.0 & 100.0 & 100.0 & 100.0 & 100.0 & 100.0 & 98.0 & 92.2 & 67.2 & 96.1 \\
KIVI 2b & \textbf{6.2}$\times$ & 98.4 & 98.4 & 98.4 & 100.0 & 96.9 & 100.0 & 100.0 & 98.1 & 89.5 & 78.1 & 65.6 & 93.1 \\
KIVI 1b & 10.2$\times$ & 0.0 & 0.0 & 0.0 & 0.0 & 0.0 & 0.0 & 0.0 & 0.0 & 0.0 & 14.1 & 10.9 & 2.3 \\
\midrule
TurboQuant 4b & 3.9$\times$ & 100.0 & 100.0 & 100.0 & 100.0 & 100.0 & 100.0 & 100.0 & 100.0 & 98.0 & 92.2 & 67.2 & 96.1 \\
TurboQuant 3b & 5.1$\times$ & 100.0 & 100.0 & 100.0 & 100.0 & 100.0 & 100.0 & 100.0 & 100.0 & 97.5 & 90.6 & 64.1 & 95.7 \\
TurboQuant 2b & \textbf{7.5}$\times$ & 100.0 & 100.0 & 100.0 & 95.3 & 100.0 & 99.6 & 99.6 & 100.0 & 96.9 & 81.2 & 62.5 & 94.1 \\
TurboQuant 1b & 14.2$\times$ & 0.0 & 0.0 & 0.0 & 0.0 & 0.0 & 0.0 & 0.0 & 0.0 & 0.0 & 96.9 & 81.2 & 16.2 \\
\midrule
KVTC 8$\times$ & 8.0$\times$ & 100.0 & 100.0 & 100.0 & 100.0 & 100.0 & 100.0 & 100.0 & 100.0 & 98.1 & 90.6 & 67.2 & 96.0 \\
KVTC 16$\times$ & \textbf{16.0}$\times$ & 100.0 & 100.0 & 100.0 & 100.0 & 100.0 & 100.0 & 100.0 & 100.0 & 98.0 & 90.6 & 67.2 & 96.0 \\
KVTC 32$\times$ & 31.9$\times$ & 96.9 & 98.4 & 95.3 & 100.0 & 100.0 & 98.4 & 99.6 & 41.9 & 98.1 & 85.9 & 68.8 & 89.4 \\
KVTC 64$\times$ & 64.6$\times$ & 62.5 & 87.5 & 59.4 & 82.8 & 98.4 & 75.8 & 89.8 & 17.8 & 94.4 & 78.1 & 64.1 & 73.7 \\
\midrule
xKV 4$\times$ & 4.0$\times$ & 100.0 & 100.0 & 100.0 & 100.0 & 100.0 & 100.0 & 100.0 & 100.0 & 98.0 & 92.2 & 71.9 & 96.5 \\
xKV 8$\times$ & \textbf{8.0}$\times$ & 100.0 & 98.4 & 100.0 & 98.4 & 100.0 & 93.4 & 99.6 & 86.9 & 98.1 & 87.5 & 67.2 & 93.6 \\
xKV 16$\times$ & 16.0$\times$ & 29.7 & 31.2 & 26.6 & 18.8 & 89.1 & 38.3 & 27.7 & 33.4 & 97.5 & 67.2 & 54.7 & 46.7 \\
xKV 32$\times$ & 32.1$\times$ & 25.0 & 31.2 & 23.4 & 17.2 & 25.0 & 30.9 & 23.8 & 40.3 & 88.0 & 37.5 & 40.6 & 34.8 \\
xKV 64$\times$ & 64.4$\times$ & 25.0 & 31.2 & 23.4 & 17.2 & 23.4 & 30.9 & 23.8 & 40.9 & 87.0 & 26.6 & 42.2 & 33.8 \\
\bottomrule
\end{tabular}
\end{minipage}\par
\clearpage

\noindent\begin{minipage}{\linewidth}
\centering\footnotesize
\captionof{table}{RULER-32K: Nemotron-3.5-L-30B. Per-task accuracy (\%) at each KV compression ratio.}
\label{tab:curve-kv-ruler-nemotron}
\begin{tabular}{@{}lrrrrrrrrrrrrr@{}}
\toprule
 & & \multicolumn{7}{c}{Needle retrieval} & \multicolumn{4}{c}{Other tasks} & \\
\cmidrule(lr){3-9}\cmidrule(lr){10-13}
Method & KV CR & S1 & S2 & S3 & MK1 & MK2 & MV & MQ & VT & CWE & QA1 & QA2 & Avg. \\
\midrule
Uncompressed & 1.0$\times$ & 100.0 & 100.0 & 100.0 & 100.0 & 100.0 & 100.0 & 100.0 & 100.0 & 98.1 & 90.6 & 84.4 & 97.6 \\
\midrule
\rowcolor[HTML]{F5E4E5} \textsc{AutoCache} & \textbf{91.3}$\times$ & 100.0 & 100.0 & 92.2 & 96.9 & 96.9 & 98.4 & 99.2 & 96.2 & 95.6 & 71.9 & 73.4 & 92.8 \\
\midrule
KIVI 4b & 3.5$\times$ & 100.0 & 100.0 & 100.0 & 100.0 & 100.0 & 100.0 & 100.0 & 100.0 & 96.6 & 89.1 & 84.4 & 97.3 \\
KIVI 3b & 4.4$\times$ & 100.0 & 100.0 & 100.0 & 100.0 & 100.0 & 100.0 & 100.0 & 100.0 & 98.1 & 90.6 & 81.2 & 97.3 \\
KIVI 2b & \textbf{6.1}$\times$ & 100.0 & 100.0 & 100.0 & 100.0 & 100.0 & 100.0 & 99.6 & 99.7 & 98.0 & 87.5 & 78.1 & 96.6 \\
KIVI 1b & 9.8$\times$ & 68.8 & 37.5 & 0.0 & 17.2 & 3.1 & 9.0 & 10.6 & 15.0 & 41.7 & 1.6 & 1.6 & 18.7 \\
\midrule
TurboQuant 4b & 3.8$\times$ & 100.0 & 100.0 & 100.0 & 100.0 & 100.0 & 100.0 & 100.0 & 100.0 & 98.1 & 89.1 & 84.4 & 97.4 \\
TurboQuant 3b & \textbf{4.9}$\times$ & 100.0 & 100.0 & 100.0 & 100.0 & 98.4 & 100.0 & 99.6 & 100.0 & 96.9 & 81.2 & 78.1 & 95.8 \\
TurboQuant 2b & 7.1$\times$ & 89.1 & 76.6 & 17.2 & 53.1 & 9.4 & 56.6 & 61.3 & 36.2 & 76.7 & 42.2 & 42.2 & 51.0 \\
TurboQuant 1b & 12.7$\times$ & 0.0 & 0.0 & 0.0 & 0.0 & 0.0 & 0.0 & 0.0 & 0.0 & 3.8 & 0.0 & 0.0 & 0.3 \\
\midrule
KVTC 8$\times$ & \textbf{8.1}$\times$ & 100.0 & 100.0 & 100.0 & 100.0 & 100.0 & 100.0 & 100.0 & 100.0 & 98.1 & 90.6 & 82.8 & 97.4 \\
KVTC 16$\times$ & 16.4$\times$ & 100.0 & 87.5 & 60.9 & 92.2 & 100.0 & 86.3 & 92.2 & 100.0 & 98.1 & 71.9 & 75.0 & 87.7 \\
KVTC 32$\times$ & 33.6$\times$ & 95.3 & 53.1 & 21.9 & 40.6 & 100.0 & 43.0 & 49.6 & 53.8 & 97.7 & 56.2 & 62.5 & 61.2 \\
KVTC 64$\times$ & 70.8$\times$ & 28.1 & 26.6 & 20.3 & 10.9 & 54.7 & 12.5 & 12.5 & 32.8 & 37.7 & 29.7 & 26.6 & 26.6 \\
\midrule
xKV 4$\times$ & \textbf{4.0}$\times$ & 100.0 & 100.0 & 92.2 & 100.0 & 100.0 & 99.2 & 100.0 & 98.8 & 98.1 & 76.6 & 75.0 & 94.5 \\
xKV 8$\times$ & 8.0$\times$ & 31.2 & 28.1 & 20.3 & 18.8 & 100.0 & 32.4 & 25.8 & 29.1 & 97.8 & 40.6 & 62.5 & 44.2 \\
xKV 16$\times$ & 15.9$\times$ & 28.1 & 26.6 & 20.3 & 17.2 & 39.1 & 28.5 & 21.1 & 37.8 & 96.6 & 26.6 & 48.4 & 35.5 \\
xKV 32$\times$ & 32.1$\times$ & 28.1 & 26.6 & 20.3 & 17.2 & 26.6 & 28.5 & 21.1 & 41.2 & 91.9 & 25.0 & 48.4 & 34.1 \\
xKV 64$\times$ & 63.7$\times$ & 28.1 & 26.6 & 20.3 & 17.2 & 26.6 & 28.5 & 21.1 & 41.2 & 91.1 & 25.0 & 45.3 & 33.7 \\
\bottomrule
\end{tabular}
\end{minipage}\par\vspace{14pt}

\noindent\begin{minipage}{\linewidth}
\centering\footnotesize
\captionof{table}{RULER-32K: Ling-3.0-tiny. Per-task accuracy (\%) at each KV compression ratio.}
\label{tab:curve-kv-ruler-ling}
\begin{tabular}{@{}lrrrrrrrrrrrrr@{}}
\toprule
 & & \multicolumn{7}{c}{Needle retrieval} & \multicolumn{4}{c}{Other tasks} & \\
\cmidrule(lr){3-9}\cmidrule(lr){10-13}
Method & KV CR & S1 & S2 & S3 & MK1 & MK2 & MV & MQ & VT & CWE & QA1 & QA2 & Avg. \\
\midrule
Uncompressed & 1.0$\times$ & 100.0 & 100.0 & 100.0 & 100.0 & 100.0 & 100.0 & 100.0 & 100.0 & 73.1 & 81.2 & 73.4 & 93.4 \\
\midrule
\rowcolor[HTML]{F5E4E5} \textsc{AutoCache} & \textbf{73.8}$\times$ & 96.9 & 98.4 & 96.9 & 98.4 & 95.3 & 99.2 & 99.2 & 96.9 & 95.9 & 64.1 & 62.5 & 91.3 \\
\midrule
KIVI 5b & 3.2$\times$ & 100.0 & 100.0 & 100.0 & 100.0 & 100.0 & 100.0 & 100.0 & 100.0 & 74.4 & 78.1 & 75.0 & 93.4 \\
KIVI 4b & \textbf{3.9}$\times$ & 100.0 & 100.0 & 100.0 & 100.0 & 100.0 & 100.0 & 100.0 & 98.1 & 90.2 & 73.4 & 71.9 & 94.0 \\
KIVI 3b & 5.2$\times$ & 62.5 & 40.6 & 32.8 & 60.9 & 1.6 & 43.8 & 52.3 & 26.6 & 34.4 & 32.8 & 15.6 & 36.7 \\
KIVI 2b & 7.7$\times$ & 0.0 & 0.0 & 0.0 & 0.0 & 0.0 & 0.0 & 0.0 & 0.0 & 0.2 & 0.0 & 0.0 & 0.0 \\
KIVI 1b & 15.0$\times$ & 0.0 & 0.0 & 0.0 & 0.0 & 0.0 & 0.0 & 0.0 & 0.0 & 0.3 & 0.0 & 0.0 & 0.0 \\
\midrule
TurboQuant 4b & 3.9$\times$ & 100.0 & 100.0 & 100.0 & 100.0 & 100.0 & 100.0 & 100.0 & 100.0 & 67.2 & 82.8 & 73.4 & 93.0 \\
TurboQuant 3b & \textbf{5.2}$\times$ & 100.0 & 100.0 & 100.0 & 100.0 & 100.0 & 100.0 & 100.0 & 98.8 & 75.0 & 78.1 & 70.3 & 92.9 \\
TurboQuant 2b & 7.7$\times$ & 85.9 & 81.2 & 62.5 & 89.1 & 45.3 & 84.8 & 91.4 & 66.2 & 88.6 & 57.8 & 42.2 & 72.3 \\
TurboQuant 1b & 15.0$\times$ & 0.0 & 0.0 & 0.0 & 0.0 & 0.0 & 0.0 & 0.0 & 0.0 & 0.9 & 0.0 & 0.0 & 0.1 \\
\midrule
KVTC 8$\times$ & 8.0$\times$ & 100.0 & 100.0 & 100.0 & 100.0 & 100.0 & 100.0 & 100.0 & 99.7 & 93.1 & 75.0 & 71.9 & 94.5 \\
KVTC 16$\times$ & \textbf{16.1}$\times$ & 100.0 & 100.0 & 100.0 & 100.0 & 100.0 & 100.0 & 100.0 & 97.8 & 97.5 & 73.4 & 76.6 & 95.0 \\
KVTC 32$\times$ & 31.4$\times$ & 87.5 & 65.6 & 84.4 & 90.6 & 100.0 & 70.3 & 84.8 & 89.1 & 97.2 & 65.6 & 68.8 & 82.2 \\
KVTC 64$\times$ & 63.4$\times$ & 25.0 & 31.2 & 23.4 & 17.2 & 75.0 & 30.1 & 25.0 & 14.1 & 96.2 & 48.4 & 54.7 & 40.0 \\
\midrule
xKV 4$\times$ & \textbf{4.0}$\times$ & 100.0 & 100.0 & 100.0 & 100.0 & 100.0 & 97.7 & 98.0 & 97.8 & 97.2 & 73.4 & 73.4 & 94.3 \\
xKV 8$\times$ & 8.0$\times$ & 25.0 & 32.8 & 26.6 & 42.2 & 93.8 & 40.2 & 42.2 & 40.0 & 96.4 & 60.9 & 71.9 & 52.0 \\
xKV 16$\times$ & 15.9$\times$ & 25.0 & 31.2 & 23.4 & 17.2 & 48.4 & 30.9 & 25.0 & 40.6 & 89.1 & 25.0 & 43.8 & 36.3 \\
xKV 32$\times$ & 31.7$\times$ & 25.0 & 31.2 & 23.4 & 17.2 & 17.2 & 30.9 & 25.0 & 37.5 & 65.6 & 21.9 & 43.8 & 30.8 \\
xKV 64$\times$ & 62.7$\times$ & 25.0 & 31.2 & 23.4 & 17.2 & 17.2 & 30.9 & 25.0 & 26.6 & 83.8 & 23.4 & 45.3 & 31.7 \\
\bottomrule
\end{tabular}
\end{minipage}\par\vspace{14pt}

\noindent\begin{minipage}{\linewidth}
\centering\footnotesize
\captionof{table}{RULER-32K: Gemma-4-12B. Per-task accuracy (\%) at each KV compression ratio.}
\label{tab:curve-kv-ruler-gemma}
\begin{tabular}{@{}lrrrrrrrrrrrrr@{}}
\toprule
 & & \multicolumn{7}{c}{Needle retrieval} & \multicolumn{4}{c}{Other tasks} & \\
\cmidrule(lr){3-9}\cmidrule(lr){10-13}
Method & KV CR & S1 & S2 & S3 & MK1 & MK2 & MV & MQ & VT & CWE & QA1 & QA2 & Avg. \\
\midrule
Uncompressed & 1.0$\times$ & 100.0 & 100.0 & 100.0 & 100.0 & 100.0 & 100.0 & 98.4 & 96.2 & 99.1 & 93.8 & 64.1 & 95.6 \\
\midrule
\rowcolor[HTML]{F5E4E5} \textsc{AutoCache} & \textbf{74.0}$\times$ & 100.0 & 100.0 & 95.3 & 100.0 & 100.0 & 96.1 & 98.8 & 95.6 & 95.8 & 79.7 & 48.4 & 91.8 \\
\midrule
KIVI 4b & \textbf{3.5}$\times$ & 100.0 & 100.0 & 100.0 & 100.0 & 100.0 & 93.0 & 93.0 & 87.8 & 96.9 & 92.2 & 64.1 & 93.4 \\
KIVI 3b & 4.5$\times$ & 90.6 & 96.9 & 46.9 & 93.8 & 100.0 & 73.4 & 72.7 & 82.5 & 75.8 & 76.6 & 57.8 & 78.8 \\
KIVI 2b & 6.3$\times$ & 34.4 & 28.1 & 0.0 & 7.8 & 1.6 & 5.9 & 4.7 & 0.3 & 0.0 & 6.2 & 6.2 & 8.7 \\
KIVI 1b & 10.4$\times$ & 0.0 & 0.0 & 0.0 & 0.0 & 0.0 & 0.0 & 0.0 & 0.0 & 0.0 & 0.0 & 0.0 & 0.0 \\
\midrule
TurboQuant 4b & 3.9$\times$ & 100.0 & 100.0 & 100.0 & 100.0 & 100.0 & 100.0 & 99.6 & 97.2 & 98.9 & 92.2 & 62.5 & 95.5 \\
TurboQuant 3b & 5.2$\times$ & 100.0 & 100.0 & 100.0 & 100.0 & 100.0 & 98.8 & 99.6 & 93.1 & 98.3 & 90.6 & 62.5 & 94.8 \\
TurboQuant 2b & \textbf{7.7}$\times$ & 100.0 & 100.0 & 92.2 & 100.0 & 100.0 & 94.1 & 96.1 & 94.7 & 90.5 & 75.0 & 65.6 & 91.7 \\
TurboQuant 1b & 15.0$\times$ & 3.1 & 3.1 & 0.0 & 0.0 & 0.0 & 0.0 & 0.0 & 0.3 & 0.0 & 0.0 & 0.0 & 0.6 \\
\midrule
KVTC 8$\times$ & 8.0$\times$ & 100.0 & 100.0 & 100.0 & 100.0 & 100.0 & 100.0 & 100.0 & 95.3 & 98.9 & 90.6 & 65.6 & 95.5 \\
KVTC 16$\times$ & \textbf{16.1}$\times$ & 100.0 & 100.0 & 98.4 & 100.0 & 100.0 & 98.0 & 99.2 & 83.4 & 95.2 & 84.4 & 64.1 & 93.0 \\
KVTC 32$\times$ & 32.4$\times$ & 93.8 & 96.9 & 51.6 & 92.2 & 98.4 & 85.9 & 86.7 & 24.1 & 96.7 & 79.7 & 57.8 & 78.5 \\
KVTC 64$\times$ & 64.8$\times$ & 3.1 & 1.6 & 7.8 & 3.1 & 62.5 & 3.9 & 3.5 & 4.7 & 97.3 & 37.5 & 39.1 & 24.0 \\
\midrule
xKV 2$\times$ & \textbf{2.0}$\times$ & 100.0 & 100.0 & 98.4 & 100.0 & 100.0 & 99.2 & 99.2 & 94.7 & 96.9 & 87.5 & 64.1 & 94.5 \\
xKV 4$\times$ & 4.0$\times$ & 100.0 & 100.0 & 95.3 & 93.8 & 100.0 & 96.5 & 92.6 & 81.2 & 99.1 & 67.2 & 48.4 & 88.6 \\
xKV 8$\times$ & 8.0$\times$ & 1.6 & 1.6 & 6.2 & 1.6 & 85.9 & 2.3 & 0.8 & 1.9 & 98.4 & 18.8 & 34.4 & 23.0 \\
xKV 16$\times$ & 15.9$\times$ & 1.6 & 1.6 & 1.6 & 3.1 & 7.8 & 3.5 & 0.8 & 0.0 & 85.0 & 7.8 & 23.4 & 12.4 \\
xKV 32$\times$ & 31.6$\times$ & 0.0 & 0.0 & 1.6 & 1.6 & 0.0 & 1.9 & 0.0 & 0.3 & 7.0 & 3.1 & 20.3 & 3.3 \\
xKV 64$\times$ & 62.7$\times$ & 0.0 & 0.0 & 0.0 & 0.0 & 0.0 & 0.8 & 1.6 & 0.0 & 1.6 & 3.1 & 14.1 & 1.9 \\
\bottomrule
\end{tabular}
\end{minipage}\par\vspace{14pt}

\endgroup

\paragraph{MRCR.}
Tables~\ref{tab:curve-kv-mrcr-qwen}--\ref{tab:curve-kv-mrcr-gemma} report
MRCR accuracy, one model per table. For \textsc{AutoCache}, each table gives
the top-1 searched compressor, the labeled point in Figure~\ref{fig:kv-main}.
Columns 2, 4, and 8 are the 2-, 4-, and 8-needle tasks. Decoding is greedy, and
Avg.\ is the mean over the three needle counts. Table conventions are the same as
for RULER.

\begingroup
\captionsetup{font=small,skip=6pt,hypcap=false}
\setlength{\tabcolsep}{2.5pt}
\renewcommand{\arraystretch}{1.0}
\noindent
\begin{minipage}[t]{0.485\linewidth}
\vspace{0pt}
\centering\footnotesize
\captionof{table}{MRCR-32K: Qwen3.5-9B. Accuracy (\%) by needle count.}
\label{tab:curve-kv-mrcr}
\label{tab:curve-kv-mrcr-qwen}
\begin{tabular}{@{}lrrrrr@{}}
\toprule
Method & KV CR & 2 & 4 & 8 & Avg. \\
\midrule
Uncompressed & 1.0$\times$ & 96.4 & 87.3 & 53.8 & 79.1 \\
\midrule
\rowcolor[HTML]{F5E4E5} \textsc{AutoCache} & \textbf{47.6}$\times$ & 90.7 & 90.0 & 51.8 & 77.5 \\
\midrule
KIVI 4b & 3.5$\times$ & 96.4 & 86.4 & 51.3 & 78.0 \\
KIVI 3b & \textbf{4.5}$\times$ & 96.4 & 85.1 & 54.9 & 78.8 \\
KIVI 2b & 6.2$\times$ & 91.4 & 69.2 & 51.6 & 70.7 \\
KIVI 1b & 10.2$\times$ & 0.0 & 0.0 & 0.0 & 0.0 \\
\midrule
TurboQuant 4b & 3.9$\times$ & 96.4 & 84.1 & 54.4 & 78.3 \\
TurboQuant 3b & \textbf{5.1}$\times$ & 96.4 & 85.3 & 53.7 & 78.4 \\
TurboQuant 2b & 7.5$\times$ & 89.1 & 60.1 & 48.8 & 66.0 \\
TurboQuant 1b & 14.2$\times$ & 0.0 & 0.0 & 0.0 & 0.0 \\
\midrule
KVTC 8$\times$ & 8.0$\times$ & 96.4 & 83.3 & 57.4 & 79.0 \\
KVTC 16$\times$ & \textbf{16.0}$\times$ & 95.4 & 86.2 & 57.0 & 79.5 \\
KVTC 32$\times$ & 32.1$\times$ & 84.6 & 59.4 & 43.0 & 62.3 \\
KVTC 64$\times$ & 64.4$\times$ & 30.3 & 23.5 & 15.2 & 23.0 \\
\midrule
xKV 4$\times$ & \textbf{3.9}$\times$ & 93.0 & 80.2 & 57.1 & 76.8 \\
xKV 8$\times$ & 8.0$\times$ & 86.4 & 59.2 & 48.1 & 64.6 \\
xKV 16$\times$ & 16.0$\times$ & 25.1 & 22.4 & 14.3 & 20.6 \\
xKV 32$\times$ & 32.0$\times$ & 20.7 & 18.2 & 12.5 & 17.1 \\
xKV 64$\times$ & 64.2$\times$ & 20.0 & 17.5 & 12.7 & 16.7 \\
\bottomrule
\end{tabular}
\end{minipage}%
\hfill
\begin{minipage}[t]{0.485\linewidth}
\vspace{0pt}
\centering\footnotesize
\captionof{table}{MRCR-32K: Nemotron-3.5-L-30B. Accuracy (\%) by needle count.}
\label{tab:curve-kv-mrcr-nemotron}
\begin{tabular}{@{}lrrrrr@{}}
\toprule
Method & KV CR & 2 & 4 & 8 & Avg. \\
\midrule
Uncompressed & 1.0$\times$ & 64.5 & 37.4 & 23.0 & 41.6 \\
\midrule
\rowcolor[HTML]{F5E4E5} \textsc{AutoCache} & \textbf{17.4}$\times$ & 57.2 & 35.1 & 26.1 & 39.5 \\
\midrule
KIVI 4b & 3.4$\times$ & 61.0 & 35.6 & 24.1 & 40.2 \\
KIVI 3b & \textbf{4.4}$\times$ & 61.3 & 34.8 & 26.0 & 40.7 \\
KIVI 2b & 6.1$\times$ & 46.7 & 27.5 & 18.0 & 30.7 \\
KIVI 1b & 9.8$\times$ & 0.0 & 0.0 & 0.0 & 0.0 \\
\midrule
TurboQuant 4b & \textbf{3.8}$\times$ & 64.0 & 32.3 & 23.8 & 40.0 \\
TurboQuant 3b & 4.9$\times$ & 42.9 & 21.2 & 20.1 & 28.1 \\
TurboQuant 2b & 7.1$\times$ & 1.2 & 1.5 & 1.5 & 1.4 \\
TurboQuant 1b & 12.7$\times$ & 0.0 & 0.0 & 0.0 & 0.0 \\
\midrule
KVTC 4$\times$ & \textbf{3.8}$\times$ & 61.7 & 34.1 & 22.0 & 39.3 \\
KVTC 8$\times$ & 8.1$\times$ & 46.7 & 28.2 & 23.6 & 32.8 \\
KVTC 16$\times$ & 16.2$\times$ & 36.5 & 18.9 & 15.4 & 23.6 \\
KVTC 32$\times$ & 32.9$\times$ & 22.5 & 16.4 & 15.9 & 18.3 \\
KVTC 64$\times$ & 68.1$\times$ & 20.7 & 14.9 & 14.3 & 16.7 \\
\midrule
xKV 2$\times$ & \textbf{2.0}$\times$ & 61.3 & 33.9 & 23.3 & 39.5 \\
xKV 4$\times$ & 3.9$\times$ & 31.6 & 17.9 & 23.6 & 24.4 \\
xKV 8$\times$ & 8.0$\times$ & 21.4 & 16.9 & 15.7 & 18.0 \\
xKV 16$\times$ & 15.9$\times$ & 20.9 & 15.9 & 17.1 & 18.0 \\
xKV 32$\times$ & 31.9$\times$ & 21.9 & 15.9 & 17.1 & 18.3 \\
xKV 64$\times$ & 63.5$\times$ & 21.8 & 18.2 & 17.1 & 19.0 \\
\bottomrule
\end{tabular}
\end{minipage}\par\vspace{14pt}

\noindent
\begin{minipage}[t]{0.485\linewidth}
\vspace{0pt}
\centering\footnotesize
\captionof{table}{MRCR-32K: Ling-3.0-tiny. Accuracy (\%) by needle count.}
\label{tab:curve-kv-mrcr-ling}
\begin{tabular}{@{}lrrrrr@{}}
\toprule
Method & KV CR & 2 & 4 & 8 & Avg. \\
\midrule
Uncompressed & 1.0$\times$ & 95.2 & 82.3 & 50.1 & 75.9 \\
\midrule
\rowcolor[HTML]{F5E4E5} \textsc{AutoCache} & \textbf{18.3}$\times$ & 91.6 & 74.8 & 49.9 & 72.1 \\
\midrule
KIVI 5b & \textbf{2.9}$\times$ & 94.3 & 77.9 & 44.6 & 72.3 \\
KIVI 4b & 3.9$\times$ & 90.5 & 69.9 & 40.4 & 66.9 \\
KIVI 3b & 5.2$\times$ & 1.1 & 1.7 & 0.8 & 1.2 \\
KIVI 2b & 7.7$\times$ & 0.0 & 0.0 & 0.0 & 0.0 \\
KIVI 1b & 15.0$\times$ & 0.0 & 0.0 & 0.0 & 0.0 \\
\midrule
TurboQuant 4b & \textbf{3.9}$\times$ & 95.1 & 71.9 & 48.4 & 71.8 \\
TurboQuant 3b & 5.2$\times$ & 90.4 & 65.1 & 43.4 & 66.3 \\
TurboQuant 2b & 7.7$\times$ & 18.9 & 11.2 & 10.7 & 13.6 \\
TurboQuant 1b & 15.0$\times$ & 0.0 & 0.0 & 0.0 & 0.0 \\
\midrule
KVTC 8$\times$ & \textbf{8.0}$\times$ & 92.7 & 76.0 & 46.0 & 71.6 \\
KVTC 16$\times$ & 16.0$\times$ & 86.5 & 58.6 & 36.9 & 60.7 \\
KVTC 32$\times$ & 31.7$\times$ & 59.1 & 41.4 & 23.4 & 41.3 \\
KVTC 64$\times$ & 63.4$\times$ & 21.7 & 15.9 & 12.4 & 16.6 \\
\midrule
xKV 2$\times$ & \textbf{1.9}$\times$ & 93.2 & 80.1 & 46.1 & 73.1 \\
xKV 4$\times$ & 3.8$\times$ & 88.4 & 62.9 & 42.1 & 64.5 \\
xKV 8$\times$ & 8.0$\times$ & 33.3 & 20.9 & 22.7 & 25.7 \\
xKV 16$\times$ & 15.9$\times$ & 19.0 & 16.3 & 14.4 & 16.6 \\
xKV 32$\times$ & 31.6$\times$ & 19.6 & 16.5 & 14.3 & 16.8 \\
xKV 64$\times$ & 62.6$\times$ & 20.9 & 17.7 & 14.6 & 17.7 \\
\bottomrule
\end{tabular}
\end{minipage}%
\hfill
\begin{minipage}[t]{0.485\linewidth}
\vspace{0pt}
\centering\footnotesize
\captionof{table}{MRCR-32K: Gemma-4-12B. Accuracy (\%) by needle count.}
\label{tab:curve-kv-mrcr-gemma}
\begin{tabular}{@{}lrrrrr@{}}
\toprule
Method & KV CR & 2 & 4 & 8 & Avg. \\
\midrule
Uncompressed & 1.0$\times$ & 62.2 & 27.8 & 15.3 & 35.1 \\
\midrule
\rowcolor[HTML]{F5E4E5} \textsc{AutoCache} & \textbf{45.5}$\times$ & 58.7 & 24.9 & 17.7 & 33.8 \\
\midrule
KIVI 5b & \textbf{2.8}$\times$ & 61.0 & 26.8 & 17.3 & 35.0 \\
KIVI 4b & 3.5$\times$ & 57.2 & 27.4 & 13.8 & 32.8 \\
KIVI 3b & 4.5$\times$ & 24.1 & 13.2 & 13.6 & 17.0 \\
KIVI 2b & 6.3$\times$ & 0.0 & 0.0 & 0.0 & 0.0 \\
KIVI 1b & 10.4$\times$ & 0.0 & 0.0 & 0.0 & 0.0 \\
\midrule
TurboQuant 4b & 3.9$\times$ & 63.6 & 26.1 & 13.1 & 34.3 \\
TurboQuant 3b & \textbf{5.2}$\times$ & 63.3 & 27.5 & 19.3 & 36.7 \\
TurboQuant 2b & 7.7$\times$ & 56.7 & 27.1 & 14.8 & 32.9 \\
TurboQuant 1b & 15.0$\times$ & 0.0 & 0.0 & 0.0 & 0.0 \\
\midrule
KVTC 8$\times$ & 8.0$\times$ & 61.1 & 21.8 & 13.5 & 32.1 \\
KVTC 16$\times$ & \textbf{16.1}$\times$ & 59.2 & 23.4 & 21.6 & 34.7 \\
KVTC 32$\times$ & 32.0$\times$ & 40.1 & 21.7 & 17.1 & 26.3 \\
KVTC 64$\times$ & 65.0$\times$ & 17.8 & 14.3 & 15.4 & 15.8 \\
\midrule
xKV 2$\times$ & \textbf{2.0}$\times$ & 61.1 & 24.4 & 18.7 & 34.8 \\
xKV 4$\times$ & 3.9$\times$ & 45.5 & 20.7 & 12.5 & 26.2 \\
xKV 8$\times$ & 8.0$\times$ & 14.2 & 9.6 & 11.2 & 11.7 \\
xKV 16$\times$ & 15.9$\times$ & 12.1 & 9.6 & 8.5 & 10.1 \\
xKV 32$\times$ & 31.8$\times$ & 12.3 & 10.5 & 7.5 & 10.1 \\
xKV 64$\times$ & 63.6$\times$ & 10.8 & 7.6 & 6.5 & 8.3 \\
\bottomrule
\end{tabular}
\end{minipage}\par

\endgroup

\end{document}